\documentclass[10pt,twocolumn,letterpaper]{article}

\usepackage[pagenumbers]{cvpr}

\usepackage{xcolor}
\usepackage{array}

\usepackage{multirow}
\newcommand{\method}{SparseGUI\xspace}

\definecolor{cvprblue}{rgb}{0.21,0.49,0.74}
\usepackage[pagebackref,breaklinks,colorlinks,allcolors=cvprblue]{hyperref}

\def\confName{CVPR}
\def\confYear{2027}

\title{SparseGUI: Accelerating Long-Horizon GUI Agents with Learned Sparse Attention}

\author{Qianran Ma \qquad Xiao Liang \qquad Lu Lu \qquad Lyle Ungar\\
University of Pennsylvania\\
{\tt\small \{qianranm,dvd99,ungar\}@engineering.upenn.edu, lu16@wharton.upenn.edu}\\
{\small\url{https://github.com/MichelleMa8/SparseGUI}}
}

\begin{document}
\twocolumn[{%
\renewcommand\twocolumn[1][]{#1}%
\maketitle
\vspace{-2.2em}
\begin{center}
  \centering
  \includegraphics[width=\textwidth]{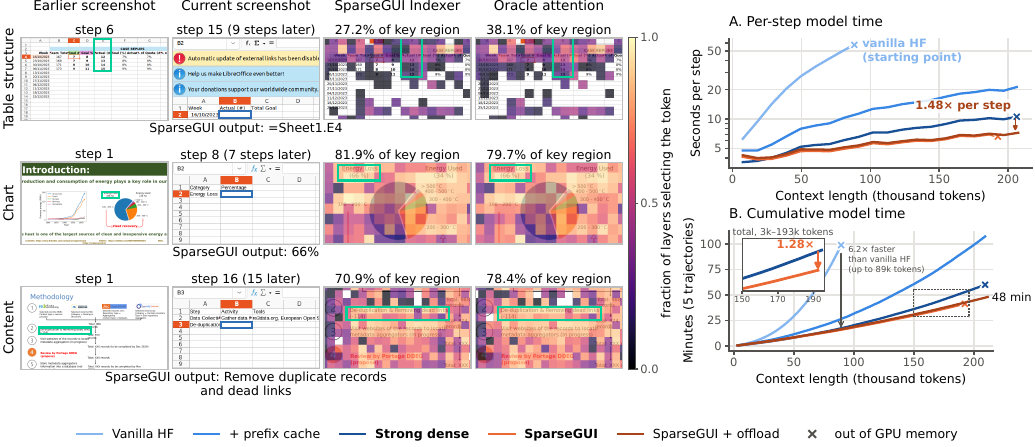}
  \vspace{-1.6em}
  \captionof{figure}{\textbf{Visual evidence selection and inference time.}
  Left: historical evidence regions (green boxes), indexer selections, and Oracle attention.
  Right: (A) median model time per step in five-step bins; (B) cumulative model time over five trajectories.
  Speedups are over strong dense: (A) \method + offload beyond 196k tokens; (B) \method over the 3k--193k-token contexts that both complete.}
  \label{fig:teaser}
\end{center}
\vspace{0.6em}
}]
\begin{abstract}

Graphical user interface (GUI) agents often need precise visual details from screenshots observed many steps earlier.
Retaining the full screenshot history preserves this evidence but increases attention costs, while truncating or downsampling history risks losing important visual information.
We introduce \method, a learned query-aware sparse attention framework that accelerates GUI agents while retaining the full screenshot history at its original resolution.
A lightweight indexer learns from a frozen agent's dense attention and selects context tokens for each decoding query and layer.
We also construct a long-range visual-dependency benchmark containing 264 actions that require evidence from distant screenshots.
On this benchmark, \method achieves 48.9\% strict accuracy, matching full-history dense attention, compared with 9.8\% for short history.
It also achieves comparable accuracy on a general evaluation set and comparable mean task scores on OSWorld-Verified.
Across five 100-step replays with EvoCUA-8B, \method achieves achieves a $1.28\times$ overall model-time speedup over shared steps and a $1.48\times$ per-step model-time speedup at 160--196k context tokens, with a $1.84\times$ decoding speedup.
With optional KV offloading, \method completes 100-step replays at 24.3\,GiB peak GPU memory, compared with 46.6\,GiB for the GPU-resident dense baseline, which runs out of memory before completing all steps.

\end{abstract}

\section{Introduction}
\label{sec:intro}

Recent advances in vision-language models (VLMs) have enabled Graphical User Interface (GUI) agents to tackle increasingly complex and long-horizon tasks across desktop applications~\cite{xie2024osworld,xue2026evocua}.
At each step, a GUI agent takes visual observations, including the current screenshot and earlier screenshots, together with textual information such as the task instruction, previous reasoning, and action history.
As the agent progresses through a sequence of actions, later decisions may depend on visual details from screenshots observed many steps earlier but absent from the textual history.
For example, an agent transferring data from a presentation to a spreadsheet may need to enter ``66\%'' from a chart it viewed seven steps earlier. Because this value was not needed at the time, it was never recorded in the agent's textual reasoning or action history and can only be recovered from the earlier screenshot (\cref{fig:teaser}, left).
Such long-range dependencies make historical screenshots an important source of visual evidence.
One direct way to preserve this evidence is to retain the full screenshot history, allowing the agent to access earlier visual information whenever it becomes relevant.

Although an agent's history contains both visual and textual information, the accumulated context is dominated by screenshots.
Each high-resolution screenshot contributes thousands of visual tokens, whereas textual instructions, reasoning, and action records occupy a much smaller portion.
In our analysis of 2,000 evaluation steps with full history, visual tokens account for 95.2\% of all input tokens, with 91.8\% coming from historical screenshots alone.
As the task progresses, this growing visual history becomes a major source of computational overhead.
Efficiently processing long-horizon GUI trajectories is therefore largely a challenge of managing long sequences of visual tokens.

However, preserving the full screenshot history also introduces substantial redundancy.
Consecutive screenshots often share the same background, interface layout, and UI elements, with only a small portion of the screen changing between actions~\cite{abaskohi2026revision}.
This redundancy has motivated several strategies for reducing visual context.
A common approach is to retain only a short window of recent screenshots~\cite{xue2026evocua}, while representing earlier interactions through textual action histories.
Other approaches prune visual tokens~
\cite{chen2024fastv,yang2025visionzip}
or compress and evict KV-cache entries~
\cite{huang2026guikv,li2024snapkv,xiao2024streamingllm}.
While effective at reducing computational or memory costs, these strategies may discard or degrade visual details that become important at later steps.
This creates a fundamental trade-off: retaining more visual evidence improves its availability for long-range reasoning, but also increases the cost of processing an ever-growing context.

To address this challenge, we introduce \method, a learned sparse attention framework for efficient long-horizon GUI inference.
Building on the query-aware token selection mechanism of DeepSeek Sparse Attention (DSA)~\cite{deepseekai2025deepseekv32exp}, \method adapts sparse attention to a pretrained GUI agent without backbone fine-tuning, unlike DSA's sparse continued training.
Our indexer reuses the backbone's post-M-RoPE queries and keys through layer-shared low-dimensional projections and learns to approximate its dense attention.
We further exclude always-attended resident tokens from supervision to focus learning on dynamically selectable context.
During inference, the indexer selects the top $B=2048$ eligible context tokens for each decoding query and layer, while retaining the complete KV history for subsequent queries.
This reduces decoding costs as visual histories grow without discarding earlier evidence.

Our evaluations show that \method accelerates long-horizon GUI inference while maintaining accuracy and task success comparable to full-history dense attention.
On our long-range visual-dependency benchmark, \method achieves 48.9\% accuracy same as dense attention.
On the general evaluation set, \method achieves 55.2\% accuracy compared with 54.8\% for dense attention; online evaluation on OSWorld-Verified~\cite{xie2024osworld} also shows comparable task success.
As the screenshot history grows, \method reaches a $1.48\times$ model execution speedup and a $1.84\times$ decoding speedup at 160--196k context tokens over an equally optimized dense baseline.
With cache offloading, \method reaches a $1.92\times$ decoding speedup beyond 196k tokens and uses 24.3\,GiB of peak GPU memory, compared with 46.6\,GiB for dense attention.

Our main contributions are summarized as follows:
\begin{enumerate}
    \item We introduce \textbf{\method}, a learned query-aware sparse attention framework that dynamically selects tokens for each decoding query while retaining full-resolution screenshot histories and a frozen backbone.

    \item We construct a \textbf{long-range visual-dependency benchmark} of 264 steps from 156 GUI trajectories, where accurate action prediction requires fine-grained visual information from distant screenshots.

    \item We demonstrate that \method achieves performance comparable to full-history dense attention in both offline step-level and online end-to-end evaluations, while reducing inference latency with increasing speedups as context length grows.
\end{enumerate}

\section{Related Work}
\label{sec:related}

\begin{figure*}[t]
  \centering
  \includegraphics[width=\textwidth]{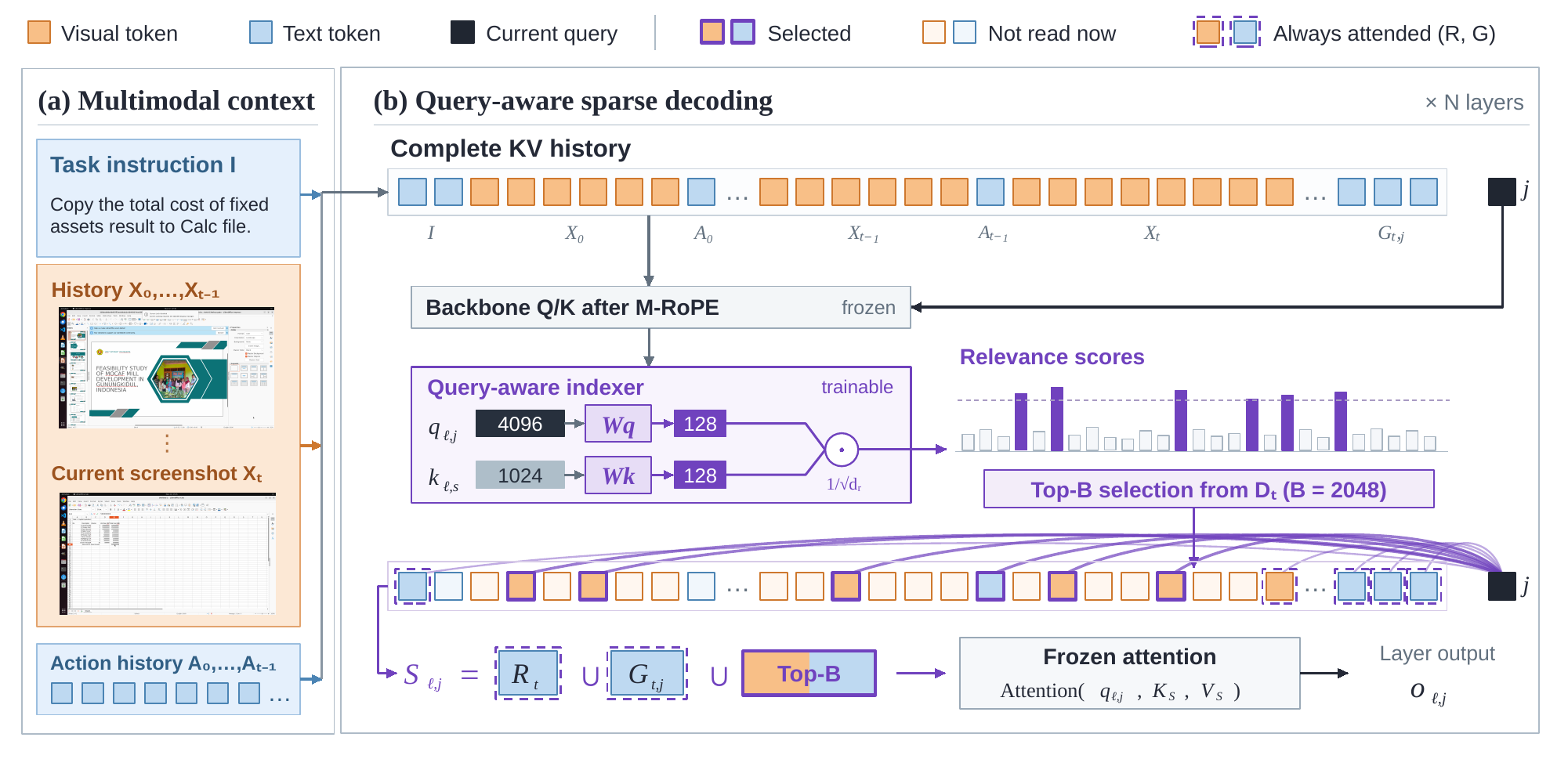}
  \caption{\textbf{\method overview.} The indexer selects the top-$B$ eligible context tokens for each decoding query and layer; attention combines them with resident and current-reply tokens while preserving the complete KV history.}
  \label{fig:method}
\end{figure*}

\paragraph{Efficient GUI Agent Inference.}
Prior work reduces GUI inference costs through visual token reduction, adaptive perception, and KV-cache compression.
ShowUI~\cite{lin2025showui} exploits UI structure to prune redundant patches, while FocusUI~\cite{ouyang2026focusui} selects instruction-relevant patches.
ReVision~\cite{abaskohi2026revision} removes temporal redundancy; Li et al.~\cite{li2026whereprune} study historical screenshot pruning, and TRACE~\cite{wang2026trace} ranks reusable visual evidence across steps.
iSHIFT~\cite{mehrotra2026ishift} adaptively activates fine-grained perception, while GUI-KV and ST-Lite~\cite{huang2026guikv,zhou2026stlite} compress GUI-specific KV caches.
Unlike these approaches, \method retains full-resolution history and sparsifies decode-time attention without discarding visual tokens.

\paragraph{Sparse Attention for Long-Context Inference.}
Sparse attention reduces long-context inference costs by limiting the tokens involved in attention computation.
StreamingLLM~\cite{xiao2024streamingllm} retains initial attention-sink tokens and a sliding window of recent tokens, while Quest~\cite{tang2024quest} dynamically selects query-relevant KV-cache pages.
DeepSeek Sparse Attention (DSA)~\cite{deepseekai2025deepseekv32exp} introduces a learned indexer for fine-grained, query-aware token selection.
Unlike DSA, which combines indexer warm-up with sparse continued pre-training of the backbone, \method targets inference-time adaptation of an existing multimodal GUI agent.

\section{\method}
\label{sec:method}

\method accelerates long-horizon GUI inference using a lightweight, query-aware indexer while keeping the pretrained backbone frozen (\cref{fig:method}).
For each decoding query and layer, the indexer selects a subset of context tokens for sparse attention, while preserving the complete KV history for subsequent queries.

At interaction step $t$, we encode the task instruction $I$, screenshots $X_0,\ldots,X_t$, and previous actions $A_0,\ldots,A_{t-1}$ into the multimodal context
\begin{equation}
    \mathcal{C}_t = [I, X_0, A_0, \ldots, X_{t-1}, A_{t-1}, X_t],
    \qquad L_t = |\mathcal{C}_t|,
    \label{eq:context}
\end{equation}
where $X_i$ and $A_i$ denote visual and textual token sequences, respectively.
The agent autoregressively generates a reply $Y_t$ containing reasoning and the next action $A_t$.

We divide the prompt positions $\mathcal{P}_t=\{1,\ldots,L_t\}$ into resident positions $\mathcal{R}_t$, which are always attended to, and eligible positions $\mathcal{D}_t=\mathcal{P}_t\setminus\mathcal{R}_t$, from which the indexer dynamically selects tokens.
The eligible positions include both visual and textual tokens.
Previously generated tokens in the current reply, denoted by $\mathcal{G}_{t,j}$, are also always attended to.
Our goal is to reduce decoding costs as the multimodal history grows while maintaining accuracy comparable to full-history dense attention.

\subsection{Lightweight Indexer for a Frozen Backbone}
\label{sec:method:indexer}

We build on EvoCUA-8B~\cite{xue2026evocua}, a GUI agent based on Qwen3-VL~\cite{bai2025qwen3vl}, and keep all backbone parameters frozen.
The model contains $N$ transformer layers with grouped-query attention (GQA)~\cite{ainslie2023gqa}, comprising $H_q$ query heads and $H_{kv}$ key-value heads of dimension $d_h$.
Its interleaved M-RoPE~\cite{bai2025qwen3vl} encodes multimodal positional information, including spatial positions within screenshots.

To adapt sparse attention without modifying the backbone, we reuse its query and key representations after M-RoPE rather than learning separate indexer representations directly from hidden states.
For decoding token $j$ and eligible context token $s$ at layer $\ell$, the indexer predicts their relevance using a low-dimensional dot product:
\begin{equation}
    r_\ell(j,s) =
    \frac{
        (W_q \mathbf{q}_{\ell,j})^\top
        (W_k \mathbf{k}_{\ell,s})
    }{\sqrt{d_r}},
    \label{eq:indexer}
\end{equation}
where $\mathbf{q}_{\ell,j}\in\mathbb{R}^{H_qd_h}$ and $\mathbf{k}_{\ell,s}\in\mathbb{R}^{H_{kv}d_h}$ concatenate the backbone's query and key heads after M-RoPE.
The trainable projections $W_q$ and $W_k$ map these features to dimension $d_r$ and are shared across all layers, introducing only 655,360 trainable parameters in EvoCUA-8B.
The projected indexer keys $W_k\mathbf{k}_{\ell,s}$ are cached and reused across subsequent decoding queries.

\subsection{Resident-Aware Indexer Training}
\label{sec:method:training}

We train the lightweight indexer to approximate the frozen backbone's dense attention distribution.
For each decoding token $j$ at layer $\ell$, we compute causal attention over the complete preceding sequence, including prompt and previously generated reply tokens, and average the attention probabilities across query heads.

Since resident tokens are always attended to during sparse decoding, the indexer does not need to learn to select them.
Including these positions in the supervision target can divert learning toward tokens that do not compete for the dynamic selection budget.
We therefore restrict the teacher distribution to the eligible positions $\mathcal{D}_t=\mathcal{P}_t\setminus\mathcal{R}_t$ and renormalize.
The student distribution applies softmax to the indexer scores over the same positions.
We optimize the indexer using KL divergence:
\begin{equation}
    \mathcal{L}_{\mathrm{idx}} =
    \frac{1}{|\Lambda|}
    \sum_{(\ell,j)\in\Lambda}
    D_{\mathrm{KL}}\left(
        \bar{p}_\ell(j,\cdot)
        \,\middle\|\,
        \operatorname{softmax}_{s\in\mathcal{D}_t}
        r_\ell(j,s)
    \right),
    \label{eq:loss}
\end{equation}
where $\bar{p}_\ell(j,\cdot)$ denotes the renormalized teacher distribution and $\Lambda$ contains all layers and supervised decoding tokens.
This resident-aware objective focuses supervision on dynamically selectable context.
Our ablation shows that excluding resident tokens improves content-token ranking, particularly in long contexts (\cref{sec:ablation}).

\subsection{Full-History Sparse Decoding}
\label{sec:method:decoding}

\paragraph{Query-Aware Token Selection.}
For each decoding token $j$ at layer $\ell$, the indexer ranks all eligible prompt positions $\mathcal{D}_t$ using \cref{eq:indexer}.
In addition to dynamically selected tokens, we retain a resident set $\mathcal{R}_t$, consisting of initial attention-sink positions~\cite{xiao2024streamingllm} and a short window of recent prompt tokens.
The attention-sink positions are identified from the frozen backbone's attention statistics.
Tokens generated earlier in the current reply, denoted by $\mathcal{G}_{t,j}$, are also always retained.
The final attention set is
\begin{equation}
    \mathcal{S}_{\ell,j} = \mathcal{R}_t \cup \mathcal{G}_{t,j} \cup \operatorname{TopB}_{s\in\mathcal{D}_t} r_\ell(j,s),
    \label{eq:select}
\end{equation}
where $\operatorname{TopB}$ selects the $B=2{,}048$ highest-scoring eligible positions, excluding resident and current-reply tokens from the selection budget.
Selection is updated independently for each decoding query and layer.
Importantly, unselected tokens remain in the complete KV history and can be retrieved by subsequent queries.

\paragraph{Sparse Attention and Complexity.}
All attention heads in layer $\ell$ attend to the keys and values at $\mathcal{S}_{\ell,j}$.
The indexer scans all eligible positions using low-dimensional representations, while the main attention reads at most $B$ dynamically selected tokens plus resident and current-reply tokens.
Although indexer scoring still scales with context length, its smaller representations reduce memory traffic compared with dense attention (\cref{sec:results:efficiency}).
When $|\mathcal{D}_t|\le B$, all eligible tokens are selected, recovering full attention.
We apply sparsity only during decoding and keep prefill dense.

\paragraph{Efficient Inference Implementation.}
Beyond sparse attention, our inference engine uses prefix caching to reuse KV states across interaction steps and CUDA graphs to reduce decoding overhead, both also enabled for the dense baseline.
For memory efficiency, \method also supports optional KV offloading, storing the full-history KV cache in host memory and transferring the required entries to the GPU.
Further details are provided in \cref{supp:impl}.

\section{Long-Range Visual Benchmark}
\label{sec:benchmark}

We construct a benchmark of GUI actions that require visual evidence from earlier screenshots.
Each sample evaluates an action at step $t$ requiring at least one fact from a screenshot at $s\leq t-5$, which cannot be recovered even by combining the current screenshot, the four preceding screenshots, the task instruction, and all preceding actions and tool calls.

\subsection{Construction and Scoring}
\label{sec:benchmark:construction}

\paragraph{Construction.}
We select trajectories marked as successful from ProCUA-SFT~\cite{jung2026procuasft} and AgentNet~\cite{wang2025opencua}, excluding those used for indexer training.
For ProCUA-SFT, we additionally group trajectories sharing the same task instruction or initial environment configuration and exclude entire groups if any member was used for training.

To cover diverse forms of visual dependency, we mine candidate actions whose evidence lies in different visual structures: text, table layouts, chart encodings, passage content, and document positions (\cref{tab:lr_types}).
We then trace this evidence to its potential source screenshots, shortlist steps with at least one required fact unavailable from the task instruction and preceding text, and deduplicate by trajectory and step.
Codex checks three conditions: (i) the source screenshots contain the required facts; (ii) at least one required fact remains unavailable even when combining the task instruction, five most recent screenshots, and all preceding text; and (iii) the reference action uses the source information correctly.

For each verified step, we annotate the facts the agent must recall from earlier screenshots, their sources, and rules for checking the predicted answers.
Each fact, together with its sources and checking rule, forms a \emph{memory requirement}.
We retain samples only when every required fact can be checked using fixed rules, such as matching text, checking a numeric range, or verifying a click location.
The final benchmark contains 264 steps from 156 trajectories across the five dependency types.
The median look-back distance is 12 steps, with a maximum of 67, where look-back distance counts the steps from the evaluated action to the most recent annotated source of its farthest required fact.

\begin{table}[t]
  \centering
  \small
  \setlength{\tabcolsep}{3pt}
  \begin{tabular}{@{}l p{0.52\linewidth} r r@{}}
    \toprule
    Type & Example action & \# & Look-back \\
    \midrule
    Text      & Type ``Scottsdale'' from earlier search results & 195 & 12 \\
    Table     & Enter \texttt{=Sheet1.E4} using a previously seen column & 38 & 12 \\
    Chart     & List workflow stages in their arrow order & 20 & 15.5 \\
    Content   & Include chromosome number and genome size in a summary & 8 & 20.5 \\
    Position  & Enter the starting slide number of a lecture series & 3 & 8 \\
    \midrule
    All       & & 264 & 12 \\
    \bottomrule
  \end{tabular}
  \caption{\textbf{Long-range benchmark composition.}}
  \label{tab:lr_types}
\end{table}

\paragraph{Scoring.}

For each sample, the agent predicts the next action from the task instruction and the recorded history before that step. A prediction is correct only if its first predicted action matches the reference action type and all annotated memory requirements pass.
We report \emph{strict accuracy} as the fraction of samples meeting both criteria.

Text checks match required words or numbers, ignoring capitalization and spacing, with ordering enforced only when specified.
Chart estimates must fall within the specified error range, clicks must land within the target region, and key presses must match the required keys.
Scoring uses fixed rules without executing predicted actions or relying on a language-model judge.
\Cref{supp:benchmark} provides further details on construction, auditing, and scoring.

\subsection{Benchmark Validation}
\label{sec:benchmark:validation}

\paragraph{Human Audit.}
Three of the authors audit 100 samples with 114 memory requirements, drawn by stratified sampling over dependency types.
For each requirement, they check that a screenshot at $s\leq t-5$ shows the required fact, and that neither the five most recent screenshots nor the instruction and preceding actions reveal it.
They also check that the reference action is correct.
The annotators judge all 100 samples valid (\cref{supp:benchmark:audit}).
The audit confirms that the benchmark samples require visual evidence beyond the recent window and the text history.

\paragraph{Evidence Masking.}

We test whether the benchmark depends on earlier visual evidence by replacing screenshots at $s\leq t-5$ that contain required facts with gray images of the same resolution (\cref{supp:benchmark:masking}).
Masking all such evidence screenshots lowers dense-attention strict accuracy from 48.9\% to 14.4\%.
As a control, masking a similar number of other historical screenshots leaves accuracy at 48.9\% (\cref{tab:supp:masking}), so the drop comes from the removed evidence and gray frames alone do not hurt accuracy.

\section{Experimental Setup}
\label{sec:setup}

All experiments use EvoCUA-8B with greedy decoding.
We set the token-selection budget to $B=2{,}048$ for sparse methods, following DSA~\cite{deepseekai2025deepseekv32exp}, unless otherwise specified.
Additional details are provided in \cref{supp:impl}.

\subsection{Data and Indexer Training}
\label{sec:setup:data}
We use ProCUA-SFT~\cite{jung2026procuasft} desktop trajectories with $1920{\times}1080$ screenshots for indexer training and general evaluation.
The data is split by task group to prevent overlap between training and held-out evaluation.
We train the indexer on 5{,}000 steps from 3{,}614 trajectories, sampled uniformly across context-length bins from 10k to 160k tokens.

\subsection{Evaluation}
\label{sec:setup:eval}

\paragraph{Step-Level Evaluation.}
We evaluate single steps offline, given the reference history, on the long-range benchmark (\cref{sec:benchmark}) and a general evaluation set.
The \emph{general evaluation set} contains 2{,}000 held-out GUI interaction steps.
It includes 1{,}595 in-distribution (ID) steps from our ProCUA-SFT test split and 405 out-of-distribution (OOD) steps from AgentNet~\cite{wang2025opencua}.
We sample across context-length bins up to 214k tokens to represent long histories (\cref{supp:general}).
We score it with \emph{step accuracy}: the first predicted action must match the reference action in type and arguments.

\paragraph{End-to-End Evaluation.}
Beyond step-level accuracy, we compare \method with full-history dense attention on complete GUI tasks in an interactive environment.
We evaluate both methods on the 361 tasks of OSWorld-Verified~\cite{xie2024osworld}, following EvoCUA's official evaluation protocol, and report their mean task scores (\cref{supp:osworld}).

\subsection{Baselines}
\label{sec:setup:baselines}

We compare \method against three strategies for reducing long-history inference costs: history truncation, visual token reduction, and selective attention over the full history.

\emph{Short history} follows EvoCUA's default setting~\cite{xue2026evocua}, retaining the current screenshot and the four preceding screenshots while preserving earlier actions as text.
\emph{Reduced-resolution history} downsamples historical screenshots to half or one-quarter of their original side lengths.

For selective attention, we evaluate \emph{StreamingLLM}~\cite{xiao2024streamingllm}, \emph{Quest}~\cite{tang2024quest}, and \emph{ST-Lite}~\cite{zhou2026stlite}.
StreamingLLM retains initial tokens and a recent window; we additionally evaluate \emph{StreamingLLM + sys.\ prompt}, which preserves the complete system prompt and task instruction.
Quest dynamically selects query-relevant KV pages of 16 tokens without training.
Unlike ST-Lite's original percentage-based KV compression, our fixed-budget adaptation selects $B$ KV positions once per interaction step and reuses them throughout the reply, without evicting unselected entries from the full KV cache.
We use the same nominal selection budget for sparse baselines (\cref{supp:baselines}).

\paragraph{Efficiency Evaluation Protocol.}
For timing, dense and sparse methods share the same inference engine, including prefix caching, pre-allocated KV caches, and CUDA graphs.
We replay five 100-step trajectories on an RTX A6000 using identical generated replies to ensure comparable timing measurements (\cref{supp:timing}).

\section{Results}
\label{sec:results}

We compare \method with dense attention and other baselines in accuracy and inference efficiency.

\begin{table}[t]
  \centering
  \footnotesize
  \setlength{\tabcolsep}{2.5pt}
  \newcommand{\ci}[2]{{\scriptsize\,[#1,\,#2]}}
  \newcommand{\gr}[1]{\textcolor{gray}{#1}}
  \begin{tabular}{@{}l c c c l@{}}
    \toprule
    Evaluation set & Dense & \gr{Oracle} & \method & $\Delta$ \\
    \midrule
    \textbf{Long-range (264)}  & 48.9 & \gr{50.4} & \textbf{48.9} & $+0.0$\ci{$-2.2$}{$+2.1$} \\
    \midrule
    \textbf{General (2{,}000)} & 54.8 & \gr{54.1} & \textbf{55.2} & $+0.4$\ci{$-0.6$}{$+1.4$} \\
    \quad ID: ProCUA (1{,}595) & 56.9 & \gr{56.5} & 57.4 & $+0.5$\ci{$-0.6$}{$+1.6$} \\
    \qquad $>$160k tokens (163) & 55.8 & \gr{52.1} & 55.2 & $-0.6$\ci{$-5.0$}{$+4.2$} \\
    \quad OOD: AgentNet (405) & 46.4 & \gr{44.7} & 46.4 & $+0.0$\ci{$-1.9$}{$+2.0$} \\
    \bottomrule
  \end{tabular}
  \caption{\textbf{Step-level accuracy (\%).} Indentation denotes subsets; parentheses give sample counts. $\Delta$: \method minus dense attention in percentage points, with paired 95\% trajectory-bootstrap confidence intervals.}
  \label{tab:acc_dense}
\end{table}

\subsection{Accuracy}
\label{sec:results:accuracy}

\paragraph{Step-Level Accuracy.}

\Cref{tab:acc_dense} shows that \method achieves accuracy comparable to full-history dense attention across all evaluation sets.
On the long-range benchmark, \method matches dense attention at 48.9\% strict accuracy.
On the general evaluation set, \method scores 55.2\% against 54.8\% for dense attention, with no statistically significant difference on either ID or OOD steps.
Oracle selection also achieves comparable accuracy, suggesting that a small token budget can retain sufficient information for accurate prediction.
Accuracy differences across context lengths show no consistent deterioration as history grows (\cref{supp:acc_length}).

\paragraph{End-to-End Task Success.}
\label{sec:results:closedloop}
\method maintains task success comparable to dense attention in a live desktop environment.
On OSWorld-Verified, it achieves a mean task score of 45.13\% versus 43.17\% for dense attention, a paired difference of $+1.96$ points with a 95\% task-bootstrap confidence interval of $[-1.73, +5.61]$.

\subsection{Efficiency}
\label{sec:results:efficiency}

\begin{figure}[t]
  \centering
  \includegraphics[width=\linewidth]{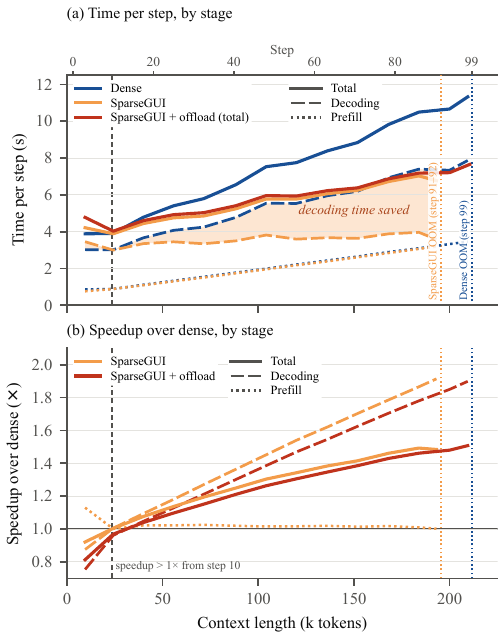}
  \caption{\textbf{Inference time and speedup by stage.} Mean times and paired speedups in 16k-token context bins.}
  \label{fig:stage_time}
\end{figure}

\method reduces decoding latency, with greater benefits as the screenshot history grows (\cref{fig:stage_time}).
Both dense attention and \method use dense prefill and exhibit similar prefill latency.
As context length increases, dense decoding time rises from 3.0 to 7.9\,s per step, while \method remains between 3.0 and 4.0\,s by restricting attention to selected tokens.
At short contexts, indexer scoring and token-selection overhead outweigh these savings; \method reaches break-even at approximately 23k tokens.

\emph{Without offloading}, \method stores the full KV cache and indexer keys on the GPU, reaching OOM at approximately 195k tokens (steps 91--92), compared with 212k tokens (step 99) for dense attention.
Within the 160--196k-token range, \method achieves a $1.84\times$ decode speedup and a $1.48\times$ model-time speedup per step.
Over the steps completed by both methods (0--90), it achieves
an overall model-time speedup of \textbf{$1.28\times$}.

\emph{With offloading}, \method stores the full KV cache in host memory, prefetches a candidate KV working set, and retrieves selected entries on demand.
Peak GPU memory drops to 24.3\,GiB, allowing all 100 steps to complete.
Beyond 196k tokens, \method achieves a $1.92\times$ decode speedup and a $1.48\times$ model-time speedup per step.
Over the steps completed by both methods (0--98), it achieves
an overall model-time speedup of \textbf{$1.27\times$}.

\subsection{Comparison with Baselines}
\label{sec:results:baselines}

\begin{table*}[t]
  \centering
  \footnotesize
  \setlength{\tabcolsep}{3.2pt}
  \newcommand{\ci}[2]{{\tiny\,[#1,\,#2]}}
  \begin{tabular}{@{}l rl rl rl cc cc@{}}
    \toprule
    & \multicolumn{2}{c}{Long-range benchmark} & \multicolumn{2}{c}{General ID} & \multicolumn{2}{c}{General OOD} & \multicolumn{2}{c}{Speedup (steps)} & \multicolumn{2}{c}{One GPU} \\
    \cmidrule(lr){2-3}\cmidrule(lr){4-5}\cmidrule(lr){6-7}\cmidrule(lr){8-9}\cmidrule(l){10-11}
    Method & Acc. & $\Delta$ vs.\ dense & Acc. & $\Delta$ vs.\ dense & Acc. & $\Delta$ vs.\ dense & 0--79 & 80--98 & Steps & GiB \\
    \midrule
    Dense (full history)   & 48.9 & -- & 56.9 & -- & 46.4 & -- & $1.00\times$ & $1.00\times$ & 99 & 46.6 \\
    \midrule
    Short history          & 9.8  & $-39.0$\ci{$-46.0$}{$-32.4$} & 56.7 & $-0.3$\ci{$-1.9$}{$+1.4$} & 43.2 & $-3.2$\ci{$-6.4$}{$-0.2$} & -- & -- & -- & -- \\
    Reduced res.\ 1/2      & 34.5 & $-14.4$\ci{$-20.0$}{$-9.1$}  & 54.2 & $-2.8$\ci{$-4.3$}{$-1.2$} & 43.0 & $-3.5$\ci{$-6.9$}{$-0.2$} & $1.44\times$ & $1.81\times$ & 100 & 26.0 \\
    Reduced res.\ 1/4      & 20.5 & $-28.4$\ci{$-35.1$}{$-22.2$} & 54.0 & $-2.9$\ci{$-4.7$}{$-1.1$} & 43.5 & $-3.0$\ci{$-6.6$}{$+1.0$} & $1.70\times$ & $2.44\times$ & 100 & 20.2 \\
    StreamingLLM           & 0.0  & $-48.9$\ci{$-56.2$}{$-41.9$} & 0.0  & $-56.9$\ci{$-59.6$}{$-54.4$} & 0.0 & $-46.4$\ci{$-51.5$}{$-41.4$} & $1.36\times$ & $1.66\times$ & 99 & 46.6 \\
    \quad + sys.\ prompt   & 12.5 & $-36.4$\ci{$-43.8$}{$-29.2$} & 53.0 & $-3.9$\ci{$-5.8$}{$-2.1$} & 40.0 & $-6.4$\ci{$-10.3$}{$-2.7$} & $1.33\times$ & $1.62\times$ & 99 & 46.6 \\
    Quest                  & 44.3 & $-4.5$\ci{$-9.4$}{$+0.4$}    & 55.0 & $-1.9$\ci{$-3.5$}{$-0.4$} & 43.7 & $-2.7$\ci{$-6.1$}{$+0.7$} & $1.19\times$ & OOM & 91--92 & 45.6 \\
    ST-Lite                & 12.9 & $-36.0$\ci{$-43.0$}{$-29.1$} & 46.2 & $-10.7$\ci{$-12.9$}{$-8.5$} & 42.5 & $-4.0$\ci{$-7.2$}{$-0.8$} & $1.23\times$ & OOM & 80 & 46.0 \\
    \midrule
    \textbf{\method}       & \textbf{48.9} & $+0.0$\ci{$-2.2$}{$+2.1$} & \textbf{57.4} & $+0.5$\ci{$-0.6$}{$+1.6$} & \textbf{46.4} & $+0.0$\ci{$-1.9$}{$+2.0$} & $1.25\times$ & OOM & 91--92 & 46.0 \\
    \textbf{\method} + offload & \multicolumn{6}{c}{\textit{same outputs as \method}} & $1.20\times$ & $1.47\times$ & 100 & 24.3 \\
    \bottomrule
  \end{tabular}
  \caption{\textbf{Accuracy and efficiency comparison.} Accuracy in \%; $\Delta$: paired difference from dense in percentage points, with 95\% trajectory-bootstrap confidence intervals. Speedup: model-time speedup over dense; Steps: completed steps; GiB: peak GPU memory. OOM: out of memory; dashes: not applicable or unmeasured.}
  \label{tab:accuracy}
\end{table*}

\begin{figure}[t]
  \centering
  \includegraphics[width=\linewidth]{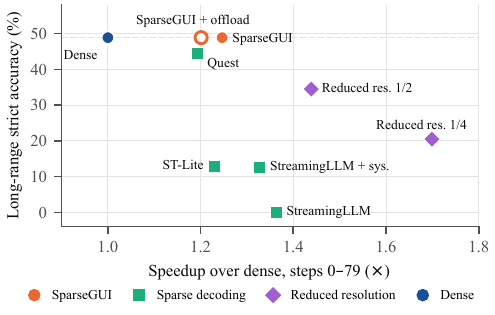}
  \caption{\textbf{Long-range accuracy versus model-time speedup.}}
  \label{fig:pareto}
\end{figure}

\Cref{tab:accuracy,fig:pareto} compare the accuracy--efficiency trade-offs of different history-reduction strategies.

\paragraph{Accuracy.}
On the long-range benchmark, short history reduces accuracy from 48.9\% to 9.8\%, highlighting the importance of retaining distant visual evidence.
Downsampling historical screenshots to half or quarter resolution also lowers accuracy to 34.5\% and 20.5\%, respectively.
StreamingLLM + sys.\ prompt and ST-Lite achieve 12.5\% and 12.9\%, indicating that their fixed selection policies struggle with long-range visual dependencies.
Quest is the strongest alternative at 44.3\%, compared with 48.9\% for \method.
On general ID and OOD steps, \method maintains accuracy comparable to dense attention, whereas the other sparse baselines show larger accuracy losses.
The original StreamingLLM configuration produces invalid action calls, resulting in 0\% step accuracy.

\paragraph{Speed and Memory.}
Over steps 0--79, reduced-resolution history and StreamingLLM achieve $1.33$--$1.70\times$ speedup, exceeding \method's $1.25\times$, but incur large long-range accuracy losses.
Quest provides a similar speedup of $1.19\times$ with lower observed long-range accuracy.
With KV offloading, \method completes all 100 steps using 24.3\,GiB of GPU memory while retaining full-resolution screenshot history and comparable dense-attention accuracy.

\section{Analysis and Ablations}
\label{sec:analysis}

\subsection{Visual Evidence Selection}
\label{sec:analysis:qualitative}
\label{sec:analysis:region}

We visualize the indexer's selections on historical screenshots to examine whether it retrieves relevant visual evidence.
\Cref{fig:teaser} (left) shows three long-range examples involving table structure, chart values, and content recall.
For each example, we visualize the selections when \method first generates a relevant detail from an earlier screenshot, such as ``66\%''.
Each token's color indicates the fraction of the 36 layers selecting it.
This position may occur during reasoning before the final action.
Oracle selects tokens using dense-attention scores on the same output prefix.
Across all three examples, \method selects tokens in the relevant visual regions.

We further quantify evidence selection using \emph{key-region recall}, the fraction of annotated evidence-region tokens selected.
We evaluate 87 samples from the 264-sample long-range benchmark with available region annotations and selection records for all methods.
Recall is averaged over each method's generated reply and layers, with equal weight per sample.
We exclude the first two layers for all methods because Quest keeps them dense.
\method achieves 10.61\% recall, close to Oracle (11.03\%) and substantially higher than Quest (4.40\%) and uniform selection (4.61\%).

\subsection{Selection Across Modalities}
\label{sec:analysis:modality}

We analyze how \method distributes its selection budget across visual and nonvisual tokens.
We sample 120 examples from the 264-sample long-range benchmark, with 30 in each interaction-step group: 0--9, 10--19, 20--39, and 40 or later.
For each required historical detail, we identify its first occurrence in the reference reply and provide the preceding reply text as a prefix.
We then record the context tokens selected to predict the detail's first token.
We count only the dynamic top-$B$ selections, excluding resident tokens and the reply prefix.
We average over output positions and layers within each sample, then weight samples equally.

\begin{table}[t]
  \centering
  \small
  \setlength{\tabcolsep}{4pt}
  \begin{tabular}{@{}l r r r@{}}
    \toprule
    Token category & Candidate & Selected & Selection rate \\
    \midrule
    Historical screenshots & 88.21 & 55.09 & 4.12 \\
    Current screenshot     & 5.90  & 9.49  & 9.53 \\
    Nonvisual              & 5.88  & 35.41 & 29.37 \\
    \bottomrule
  \end{tabular}
  \caption{\textbf{Token selection by modality (\%).} Candidate: share of eligible tokens; Selected: share of selected tokens; Selection rate: fraction selected within each category.}
  \label{tab:modality}
\end{table}

Historical screenshots account for 88.21\% of candidate tokens but only 55.09\% of selections, while nonvisual tokens have the highest selection rate (29.37\%; \cref{tab:modality}).
Together with the key-region analysis (\cref{sec:analysis:region}), these results suggest that \method prioritizes nonvisual context while retaining access to relevant historical visual evidence.

\subsection{Ablations}
\label{sec:ablation}

\paragraph{Per-Token Re-Selection.}

We examine how often the indexer must update its history-token selection within a reply.
Variants re-select history tokens every $K$ output tokens and reuse the selection in between.
The once-per-step variant ($K=\infty$) selects with the first decoding query at each layer and keeps that selection for the whole reply.
All variants use the same indexer, budget, and resident tokens, always attend to tokens generated in the current reply, and select again at the next interaction step.
We evaluate them on all 264 long-range samples.

Selecting once per step reduces strict accuracy from 48.9\% to 10.6\%, while action-type accuracy changes only slightly (85.6\% vs. 83.3\%; \cref{tab:ablation}, top).
A fixed selection can often identify the correct action type but fails to recall the values its arguments need from earlier screenshots.
Re-selecting every two tokens matches per-token re-selection (48.5\%), but accuracy drops to 36.4\% at four tokens and 18.2\% at eight, where switching selections mid-reply also breaks the action format (\cref{supp:interval}).
These results support re-selecting history tokens for every output token.

\begin{table}[t]
  \centering
  \small
  \renewcommand{\arraystretch}{1.12}
  \begin{tabular*}{\columnwidth}{@{\extracolsep{\fill}}l r r@{}}
    \toprule
    \textit{(a) Selection frequency} & Strict acc. & Action-type acc. \\
    \addlinespace[2pt]
    \textbf{Per output token} & \textbf{48.9} & \textbf{85.6} \\
    Every 2 tokens & 48.5 & 85.2 \\
    Every 4 tokens & 36.4 & 69.3 \\
    Every 8 tokens & 18.2 & 37.5 \\
    Once per interaction step & 10.6 & 83.3 \\

    \addlinespace[1.5ex]
    \textit{(b) Training target} & Coverage & Top-$B$ recall \\
    \addlinespace[2pt]
    \textbf{Content only} & \textbf{85.71} & \textbf{73.46} \\
    Content + resident tokens & 84.40 & 69.13 \\
    Content + sink tokens & 84.31 & 68.94 \\
    \bottomrule
  \end{tabular*}
  \caption{\textbf{Ablation results (\%).} Bold indicates default settings.}
  \label{tab:ablation}
\end{table}

\paragraph{Excluding Resident Tokens from Supervision.}

We examine whether always-retained tokens should be included in the indexer's training target.
We train three indexers with identical initialization, data, and sample order for one-quarter of the full training schedule.
The training targets include either dynamically selectable content tokens only, content plus all 13 resident tokens, or content plus the five attention sinks.
During evaluation, all variants retain the same resident tokens and select $B$ additional content tokens, isolating the effect of the training target.

We evaluate token-ranking quality on 7{,}286 held-out ProCUA-SFT steps (\cref{tab:ablation}, bottom).
\emph{Coverage} measures the fraction of dense attention mass on content tokens captured by the selection, while \emph{top-$B$ recall} measures overlap with Oracle's top-$B$ content tokens.
Including resident tokens reduces coverage by 1.31 percentage points and top-$B$ recall by 4.33 points.
The coverage gap increases to 2.37 points for contexts of 100k--160k tokens.
Including only the five sink tokens causes a similar degradation, indicating that attention sinks account for most of the observed loss.
These results support our design of excluding resident tokens from indexer supervision to improve content-token ranking.

\section{Conclusion}
\label{sec:conclusion}

We introduced \method, a learned sparse attention framework that accelerates long-horizon GUI agents while retaining full-resolution screenshot histories.
Its query-aware indexer selects history tokens for each decoding query, reducing attention cost while keeping the full KV history available.
Experiments demonstrate accuracy comparable to full-history dense attention, with increasing decoding speedups as visual history grows.

\paragraph{Limitations and Future Work.}
\method currently applies sparse attention only during decoding, while prefill still uses dense attention.
Our experiments also use a single GUI agent backbone, EvoCUA-8B~\cite{xue2026evocua}.
Because the indexer operates on the backbone's own query and key features, each new backbone requires training its own indexer.
Future work could evaluate \method on GUI agents of other architectures and scales, extend sparsity to prefill, and combine \method with complementary techniques such as visual token pruning to further reduce inference cost.

{
    \small
    \bibliographystyle{ieeenat_fullname}
    \bibliography{main}
}

\clearpage
\appendix

\section{Implementation Details}
\label{supp:impl}

\paragraph{Backbone and indexer.}
We use the \texttt{EvoCUA-8B-20260105} checkpoint.
In the notation of \cref{sec:method:indexer}, $N=36$, $H_q=32$, $H_{kv}=8$, and $d_h=128$, giving concatenated query and key dimensions of 4{,}096 and 1{,}024, respectively.
With $d_r=128$, the indexer consists of two bias-free projections, $W_q\in\mathbb{R}^{128\times4096}$ and $W_k\in\mathbb{R}^{128\times1024}$, totaling 655{,}360 trainable parameters.

\paragraph{Training data.}
We sample 1{,}250 steps from each of four context-length bins: 10--25k, 25--50k, 50--100k, and 100--160k tokens, as described in \cref{sec:setup:data}.
At each sampled step, the frozen dense backbone generates a greedy reply from the reference history, capped at 256 tokens.
The decoding queries used to predict these tokens, covering both reasoning and actions, provide supervision for the indexer in \cref{eq:loss}.
To limit memory usage, we compute teacher attention and backpropagate the indexer loss one layer at a time.

\paragraph{Optimization.}
We train for one pass over the sampled trajectories on eight RTX A6000 GPUs.
The 452 optimizer updates take 6.3 hours, excluding validation.
Each GPU processes at most one trajectory per update, accumulating gradients over its sampled steps.
Gradients are averaged across all sampled steps before each update.
We use AdamW with $(\beta_1,\beta_2)=(0.9,0.99)$, weight decay 0.01, and gradient-norm clipping at 1.0.
The learning rate increases linearly to $10^{-3}$ over 20 warm-up updates and remains constant thereafter.
We use the final checkpoint for evaluation; training curves are provided in \cref{supp:training}.

\paragraph{Resident-token calibration.}
We calibrate the resident set $\mathcal{R}_t$ using 305 steps from the ProCUA-SFT validation split.
For each layer, we identify initial positions that consistently attract attention across samples while having small value-vector norms relative to the sequence median.
Taking the union across layers yields five attention sinks at zero-based prompt positions $\{0,2,5,16,19\}$.
Attention statistics near the decoding query determine an additional window of eight recent prompt tokens, giving 13 resident positions in total.
We fix this resident set throughout training and evaluation.

\paragraph{KV offloading.}
With offloading, the full KV cache resides in pinned host memory, while the indexer keys remain on the GPU.
At the first decoding query of each interaction step, we prefetch the top 16{,}384 candidate KV rows per layer, ranked by the indexer.
Subsequent queries continue to score all eligible positions and fetch selected rows from host memory on demand, preserving access to the complete history.
During dense prefill, we stream historical KV states through two alternating GPU buffers, one layer at a time, and write newly computed states back to host memory.

\section{Indexer Training}
\label{supp:training}

\begin{figure*}[t]
  \centering
  \includegraphics[width=\textwidth]{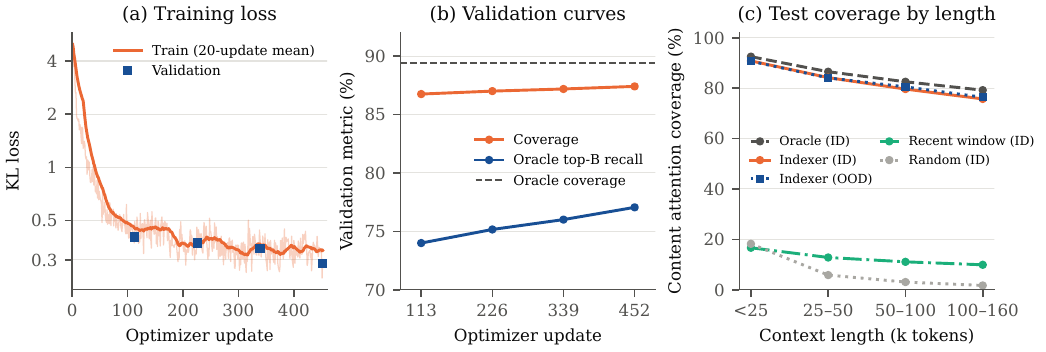}
  \caption{\textbf{Indexer training.}
  (a) Training KL loss and validation loss.
  (b) Validation coverage and recall of Oracle's top-$B$ tokens at each checkpoint.
  (c) Test coverage by context length on ProCUA-SFT (ID) and AgentNet (OOD).}
  \label{fig:supp:training}
\end{figure*}

\Cref{fig:supp:training} summarizes the training dynamics and token-ranking quality of the indexer.

\paragraph{Training dynamics.}
We save a checkpoint after each quarter of the training data, at updates 113, 226, 339, and 452, and validate it on 102 steps from 16 held-out ProCUA-SFT trajectories.
The 20-update mean of the training KL loss drops from 2.37 to 0.48 over the first 100 updates and then decreases slowly to 0.34 (\cref{fig:supp:training}(a)).
Validation coverage rises only from 86.8\% at the first checkpoint to 87.4\% at the final checkpoint, already close to Oracle's 89.4\%.
Recall of Oracle's top-$B$ tokens continues to increase, from 74.0\% to 77.1\% (\cref{fig:supp:training}(b)).
We use the final checkpoint for all evaluations.

\paragraph{Test coverage.}
We evaluate the final indexer on 7{,}286 ProCUA-SFT test steps and 1{,}960 AgentNet steps.
As context length increases, attention coverage decreases for both the indexer and Oracle under the fixed selection budget.
Nevertheless, the indexer remains within 3.5 percentage points of Oracle across all evaluated ID context lengths and shows similar trends on OOD data (\cref{fig:supp:training}(c)).
Importantly, coverage measures how much dense attention mass is captured, rather than whether the selected tokens provide sufficient information for the correct action.
Thus, lower coverage does not necessarily imply lower task accuracy, consistent with our accuracy results across context lengths (\cref{fig:acc_length}).

\section{Evaluation Data}
\label{supp:data}

\subsection{General Evaluation Set}
\label{supp:general}

The general evaluation set assesses step-level accuracy on ordinary GUI interactions across a wide range of history lengths.
It contains 2{,}000 held-out steps from 1{,}121 trajectories: 1{,}595 in-distribution (ID) steps from the ProCUA-SFT test split (\cref{sec:setup:data}) and 405 out-of-distribution (OOD) steps from AgentNet~\cite{wang2025opencua}.
The AgentNet samples come from Ubuntu trajectories with at least 30 steps, collected through a different pipeline with human-annotated actions.

We stratify samples into six full-history context-length bins: 0--16k, 16--32k, 32--64k, 64--128k, 128--160k, and above 160k tokens, with a maximum of approximately 214k tokens.
The last bin extends beyond the indexer's 160k-token training range.
Within each bin, we select at most three steps per trajectory using a reproducible hash-based sampling procedure, independent of model outputs.
Samples included in the long-range benchmark are excluded.

\paragraph{Step accuracy.}
A prediction is correct if its first executable action matches the reference action in type and arguments, after normalizing equivalent tool-call sequences.
For pointer actions, coordinates must be within a Euclidean distance of 20 on the agent's 0--999 coordinate grid.
Typed text and key inputs must match under the agent's execution semantics, while scroll actions must have the same direction.

\subsection{Long-Range Benchmark Construction and Scoring}
\label{supp:benchmark}

The long-range visual-dependency benchmark evaluates whether an agent can use earlier screenshots to choose its next action.
Each sample includes the reference history, a reference action, and explicit requirements for the visual information needed by that action.
We construct the benchmark in four stages: candidate mining, verification, annotation and scoring, and final review.

\subsubsection{Candidate Mining}
\label{supp:benchmark:mining}
\label{supp:benchmark:definition}

\paragraph{A qualifying step needs a fact from beyond the recent window.}
A step $t$ qualifies when a necessary part of its reference action requires a fact from a screenshot at $s\leq t-5$.
This fact must be unavailable even when combining the task instruction, all preceding replies and tool calls, and the recent visual window $W_t=(X_{t-4},\ldots,X_t)$.
Here, $X_t$ denotes the screenshot immediately before action $t$, so $W_t$ contains four historical screenshots and the current screenshot.
We use zero-based action indices after trajectory conversion.
During benchmark construction, we use the reference action and its explanation to identify the required visual facts.
During evaluation, the agent receives only the task instruction and the history preceding that action.

\paragraph{Mining excludes indexer training tasks.}
We mine trajectories with recorded successful termination from ProCUA-SFT~\cite{jung2026procuasft} and AgentNet~\cite{wang2025opencua}, excluding those used for indexer training.
For ProCUA-SFT, we further apply a stricter exclusion: trajectories sharing an environment setup identifier or a normalized task instruction are grouped together, and any group containing a training trajectory is excluded.

To cover diverse forms of visual dependency, we search for steps whose action content or target may depend on text, tables, charts, passage content, or document positions in earlier screenshots.
Recorded actions and explanations provide clues, such as reused values or references to previously viewed tables, charts, passages, and pages.
We use these clues to identify potential source screenshots, aided by optical character recognition and visual-language-model checks where applicable.
We shortlist steps only when at least one required fact is unavailable from the task instruction and preceding text.
After removing unreliable action conversions and duplicate trajectory--step pairs, we pass the candidates to visual verification.

\subsubsection{Verification}
\label{supp:benchmark:verification}

Codex verifies whether each shortlisted step satisfies the visual-dependency criterion described in \cref{supp:benchmark:mining}.
It examines the designated source screenshots, all five screenshots in $W_t$, the task instruction, and all preceding replies and tool calls, inspecting additional historical screenshots as needed.
It checks whether the sources contain the required facts, whether those facts can be recovered from the recent window and preceding text, and whether the reference action uses them correctly.
For click actions, Codex also identifies the intended target on the current screenshot and verifies that the reference coordinate falls within it.

A fact is considered available only if its value and relevant associations can be recovered, including through paraphrases or combinations of visible clues.
For example, an unrelated occurrence of a number does not reveal its association with a particular table row or chart category.
We reject steps with unsupported reference values, ambiguous sources, or required information already available without earlier screenshots.
For each decision, we record the supporting source, recent-window, and text evidence, along with the screenshot indices inspected.

\subsubsection{Annotation and Scoring}
\label{supp:benchmark:annotation}
\label{supp:benchmark:scoring}

\paragraph{Annotations specify the required memory.}
For each visually verified step, we annotate every necessary part of the reference action that depends on earlier visual information.
Each memory requirement specifies the source screenshot indices, the fact to recall, and a matching rule.
Text requirements also specify reference substrings and their roles.
For example, a reference row contains \texttt{Grid} and the value \texttt{722183} in two different columns, each representing a distinct field.
Since \texttt{Grid} is already visible in the recent window, only the two field-specific values require recall.
Although the numeric values are identical, we annotate them as separate requirements and require each to appear in its corresponding output column.

We retain only samples whose memory requirements can be checked deterministically.
We exclude translations, free paraphrases, summaries, and relationship descriptions that require open-ended semantic judgment.
Each sample's dependency type (\cref{tab:lr_types}) records which of the five visual structures targeted during mining (\cref{supp:benchmark:mining}) holds the required evidence.
The type describes the evidence, while the annotated requirements determine whether a sample qualifies.
For example, a Content sample may qualify when a summary recalls literal facts such as a chromosome number and genome size.

\paragraph{Strict scoring requires every memory requirement to pass.}
We evaluate each prediction against its annotated memory requirements.
A prediction receives a score of one only if its first action matches the reference action type and every memory requirement passes; otherwise, it receives zero.
Before applying these checks, we normalize equivalent tool-call sequences, such as text entry followed by Enter and text entry ending in a newline.
Empty or unparsable predictions also receive zero.
Strict accuracy is the mean of these binary scores.
All scoring rules are deterministic and fall into five categories (\cref{tab:supp:memory_rules}).

\begin{table}[t]
  \centering
  \small
  \setlength{\tabcolsep}{3pt}
  \begin{tabular}{@{}l p{0.56\linewidth} r@{}}
    \toprule
    Rule & Required match & Count \\
    \midrule
    Literal & All normalized reference spans & 262 \\
    Ordered & All spans in the annotated order & 9 \\
    Numeric & Chart estimate within its tolerance & 7 \\
    Region & Correct click inside the target region & 3 \\
    Empty field & One specified key call & 2 \\
    \midrule
    Total & & 283 \\
    \bottomrule
  \end{tabular}
  \caption{\textbf{Memory-requirement scoring rules.} Counts refer to individual requirements.}
  \label{tab:supp:memory_rules}
\end{table}

For text-based requirements, we normalize Unicode (NFKC), case, whitespace, typographic quotes, and valid numeric thousands separators, while preserving decimal points, signs, identifiers, and formula operators.
We enforce annotated span order and field assignments, including cases where identical values appear in different columns.
Boundary checks prevent matches within longer numbers or identifiers, and explicitly specified alternative phrases are accepted.
Requirements with binding annotations additionally enforce that associated spans occur within the same segment, separated by commas, semicolons, tabs, or newlines.

For other requirements, chart estimates must fall within an annotated tolerance based on the chart's ticks and resolution, while explicitly printed numbers use literal checks.
Click predictions must fall inside the target rectangle after coordinate conversion.
Missing-value markers such as \texttt{N/A} must match the corresponding field and have supporting source evidence.
For the two empty-field samples, the prediction must contain exactly one specified Tab or Enter call, without additional calls or text entry.

The scorer evaluates only these encoded constraints; free-text role descriptions do not introduce additional checks.
Thus, strict accuracy measures satisfaction of the annotated requirements, without verifying every additional statement or the full execution of multi-call actions.

\subsubsection{Final Dataset}
\label{supp:benchmark:quality}
The verification and annotation stages retain 264 of the 324 shortlisted steps.
The resulting set covers 156 trajectories and contains 283 memory requirements.
The 60 exclusions comprise 47 cases requiring semantic judgment and 13 cases with reference, source, dependency, or scoring problems.

Full-history contexts contain 13{,}629--173{,}665 text and visual tokens under EvoCUA-8B's input encoding.
For each requirement, we measure the distance from the evaluated step to its latest annotated source; a sample's distance is the largest across its requirements.
The median is 12 steps, with a range of 5--67.

\subsection{Long-Range Benchmark Validation}
\label{supp:benchmark:validation}

\subsubsection{Human Audit}
\label{supp:benchmark:audit}

\paragraph{We audit a stratified sample of 100 samples.}
We draw 100 of the 264 samples with a fixed seed, stratified by dependency type.
The sample spans 83 trajectories and 114 memory requirements.
We oversample the smaller types and include every Content and Position sample (\cref{tab:supp:audit}(b)).
Look-back distances of 5--9, 10--19, and at least 20 steps account for 31, 48, and 21 samples.

\paragraph{Annotators check each requirement against the history.}
Three of the authors serve as annotators and label the samples in a web interface.
The interface shows the screenshot history, the task instruction, the preceding actions, the reference action, and each memory requirement with its annotated source screenshot.
For each sample, annotators judge whether the reference action is correct.
For each requirement, they judge three conditions.
First, the annotated source screenshot shows the required fact; if it does not, annotators may name another screenshot at $s\leq t-5$ that does.
Second, the five most recent screenshots do not show the fact.
Third, the task instruction and the preceding actions and tool calls do not state it.
Every question accepts yes, no, or unsure.
A sample is valid when the reference action is correct and every requirement satisfies all three conditions.

\paragraph{Two annotators overlap and a third resolves uncertain cases.}
The first two annotators each label 60 samples, 20 of them shared.
The third annotator relabels the eight samples that the second annotator left undecided because of unsure answers.
\Cref{tab:supp:annotators} shows that all unsure labels come from the second annotator and fall in exactly these eight samples.
For each question, a yes or no answer overrides unsure, and the majority of the remaining answers gives the consensus label.
No question receives both yes and no, so every consensus label is decided.
A sample is valid when all its consensus labels pass, and we report Wilson 95\% intervals.
The two main annotators spend a median of 60\,s and 102\,s per sample.

\begin{table}[t]
  \centering
  \footnotesize
  \setlength{\tabcolsep}{3pt}
  \begin{tabular}{@{}l c ccc ccc@{}}
    \toprule
    & & \multicolumn{3}{c}{Reference action} & \multicolumn{3}{c}{Requirement checks} \\
    \cmidrule(lr){3-5} \cmidrule(l){6-8}
    Annotator & Samples & Pass & Fail & Unsure & Pass & Fail & Unsure \\
    \midrule
    A1 & 60 & 60 & 0 & 0 & 212 & 1 & 0 \\
    A2 & 60 & 54 & 0 & 6 & 193 & 0 & 2 \\
    A3 & 8  & 8  & 0 & 0 & 24  & 0 & 0 \\
    \bottomrule
  \end{tabular}
  \caption{\textbf{Labels per annotator.} A1 and A2 share 20 samples; A3 relabels the eight samples where A2 answers unsure. Requirement checks count three labels per memory requirement: the source shows the fact, the recent window lacks it, and the text history lacks it.}
  \label{tab:supp:annotators}
\end{table}

\begin{table}[t]
  \centering
  \footnotesize
  \setlength{\tabcolsep}{3pt}
  \begin{tabular}{@{}l r r c@{}}
    \toprule
    \textit{(a) Check} & Total & Pass & Rate [95\% CI] \\
    \midrule
    Reference action correct & 100 & 100 & 100.0 [96.3, 100.0] \\
    Annotated source shows fact & 114 & 113 & 99.1 [95.2, 99.8] \\
    Some screenshot at $s\leq t-5$ shows fact & 114 & 114 & 100.0 [96.7, 100.0] \\
    Recent window lacks fact & 114 & 114 & 100.0 [96.7, 100.0] \\
    Instruction and actions lack fact & 114 & 114 & 100.0 [96.7, 100.0] \\
    \midrule
    Valid sample & 100 & 100 & 100.0 [96.3, 100.0] \\
    \bottomrule
  \end{tabular}

  \vspace{1ex}
  \begin{tabular}{@{}l r r r@{}}
    \toprule
    \textit{(b) Type} & Benchmark & Audited & Valid \\
    \midrule
    Text     & 195 & 59 & 59 \\
    Table    & 38  & 17 & 17 \\
    Chart    & 20  & 13 & 13 \\
    Content  & 8   & 8  & 8 \\
    Position & 3   & 3  & 3 \\
    \midrule
    All      & 264 & 100 & 100 \\
    \bottomrule
  \end{tabular}
  \caption{\textbf{Human audit of the long-range benchmark.} (a) Consensus results per check; the first and last rows count samples, the others count memory requirements. (b) Validity by dependency type.}
  \label{tab:supp:audit}
\end{table}

\paragraph{The annotators judge all 100 samples valid.}
\Cref{tab:supp:audit} shows that every check passes on at least 99.1\% of labels, and the 95\% interval places sample validity at or above 96.3\%.
No required fact appears in the recent window or the text history.

The two main annotators label 20 samples in common.
They give the same reference-action label on 18 of them (90.0\%).
On the other two, the first annotator answers yes and the second answers unsure, and the third annotator labels both reference actions correct.
On the 22 memory requirements in these samples, they agree on every check except one text-history check, where the first annotator answers no and the second answers unsure.
The two annotators never give opposite answers.

\paragraph{The third annotator resolves the uncertain samples.}
Of the eight samples that the third annotator relabels, six receive a valid label with no reported issue.
The remaining two, together with two samples flagged by the first annotator, fall into the groups below.

\emph{Valid samples with caveats (2 samples).}
In one sample, the reference action types the correct next table row, but rows the agent typed earlier in Cyrillic never appear on screen because the recording environment failed to enter those characters.
This display error leaves the correct next action unchanged, because the row values come from the source screenshot.
In the other, the instruction already contains the phrase ``born-digital,'' but only the source screenshot shows that the agent must enter this phrase at this step.

\emph{Incomplete source annotation (2 samples).}
One requirement cites the wrong source screenshot, but the fact appears on another screenshot at $s\leq t-5$.
Another action depends on two slides, while the annotation lists only one of them.
Both samples stay valid because the required fact appears only before the recent window.

\subsubsection{Evidence Masking}
\label{supp:benchmark:masking}

To validate that our benchmark genuinely tests long-range visual dependencies, we mask historical screenshots containing the required evidence and measure the effect on action prediction.
If these screenshots contain information necessary for the action, evidence masking should reduce strict accuracy, whereas masking unrelated screenshots should have little effect.

\paragraph{We identify and mask historical evidence screenshots.}
Because the same fact may appear in multiple historical screenshots, we construct $S^\ast$, the set of identified screenshots at $s\leq t-5$ that contain the required evidence.
We use EasyOCR to locate annotated facts in their original visual form, supplemented by page-matching rules for Impress and Calc and template matching for other applications.
A vision-language model (GPT-5.6 Luna) verifies additional candidates, with uncertain cases conservatively included in $S^\ast$.

The \emph{All evidence} condition replaces screenshots in $S^\ast$ with uniform gray images of the same resolution, preserving token counts and positions.
The \emph{Random} control masks unrelated historical screenshots at similar distances, matching the number of masked screenshots whenever possible.
For samples with insufficient non-evidence screenshots, \emph{Random} masks fewer images.
We therefore separately evaluate the 226 samples where both conditions mask the same number of screenshots.
Both conditions use dense attention (\cref{sec:setup:eval}) and prefill the full history from scratch.

\begin{table}[t]
  \centering
  \footnotesize
  \setlength{\tabcolsep}{3pt}
  \newcommand{\dci}[3]{\begin{tabular}[c]{@{}c@{}}#1\\[-2pt]{\tiny[#2,\,#3]}\end{tabular}}
  \begin{tabular}{@{}l c c c c c@{}}
    \toprule
    \textit{(a) Condition} & Masked & Strict & $\Delta$ strict & Action & $\Delta$ action \\
    \midrule
    None (dense) & 0.0 & 48.9 & -- & 83.7 & -- \\
    All evidence & 5.2 & 14.4 & \dci{$-34.5$}{$-41.8$}{$-27.4$} & 83.0 & \dci{$-0.8$}{$-3.4$}{$+1.8$} \\
    Random & 4.0 & 48.9 & \dci{$+0.0$}{$-3.0$}{$+3.0$} & 83.7 & \dci{$+0.0$}{$-2.3$}{$+2.3$} \\
    \bottomrule
  \end{tabular}

  \vspace{1ex}
  \begin{tabular}{@{}l r c c@{}}
    \toprule
    \textit{(b) Subset} & $N$ & All evidence & Random \\
    \midrule
    All samples & 264 & \dci{$-34.5$}{$-41.8$}{$-27.4$} & \dci{$+0.0$}{$-3.0$}{$+3.0$} \\
    Count-matched & 226 & \dci{$-33.2$}{$-41.5$}{$-25.2$} & \dci{$+1.3$}{$-1.8$}{$+4.5$} \\
    \bottomrule
  \end{tabular}
  \caption{\textbf{Evidence masking.} Dense-attention accuracy (\%) on the 264 long-range samples. (a) Masked: screenshots masked per sample on average; $\Delta$: paired difference from the unmasked reference in points. (b) $\Delta$ strict by subset. Brackets: paired 95\% trajectory-bootstrap intervals. Count-matched: Random masks exactly $|S^\ast|$ screenshots.}
  \label{tab:supp:masking}
\end{table}

\paragraph{Evidence masking reveals dependence on distant visual facts.}
As shown in \cref{tab:supp:masking}, masking the required evidence substantially reduces strict accuracy, whereas random masking produces no statistically detectable change.
This contrast persists on the count-matched subset, suggesting that the degradation results from removing relevant visual information rather than simply masking historical screenshots.

Notably, action-type accuracy remains nearly unchanged.
This suggests that agents often identify the correct action type but fail to recover the historical details needed for its arguments.

Of the 264 samples, 38 remain correct after all evidence is masked.
Many of these answers are world knowledge the model already holds, such as conference host cities (San Diego, Lake Tahoe) and well-known people (Ada Lovelace, Rosalind Franklin).
Others are standard values, such as the molecular-weight ladder on a Western blot, or short answers that are easy to guess, such as small counts and sequential labels (Group B, Group C).
Despite these cases, the contrast between evidence and random masking provides independent support for the benchmark's validity.
\section{Baselines and Timing Protocol}
\label{supp:protocol}

\subsection{Baseline Implementations}
\label{supp:baselines}

\Cref{tab:baselines} summarizes how each method accesses the screenshot history.
All decode-time sparse methods retain the current reply outside the prompt-token budget $B$.
\method additionally retains its calibrated resident set (\cref{supp:impl}).
We describe the baseline implementations and adaptations below.

\begin{table}[t]
  \centering
  \footnotesize
  \setlength{\tabcolsep}{2.5pt}
  \begin{tabular}{@{}l p{0.50\linewidth} c c@{}}
    \toprule
    Method & What the model reads & Select & Full \\
    \midrule
    \multicolumn{4}{@{}l}{\textit{Reference}} \\
    Dense & All history tokens & -- & \checkmark \\
    \midrule
    \multicolumn{4}{@{}l}{\textit{Fewer screenshots}} \\
    Short history & Screenshots and replies of the last 4 steps; earlier steps as action text & -- & $\times$ \\
    \midrule
    \multicolumn{4}{@{}l}{\textit{Fewer tokens per screenshot}} \\
    Reduced res. & Past screenshots at $1/2$ or $1/4$ side length (510 or 120 instead of 2{,}040 tokens) & -- & $\times$ \\
    \midrule
    \multicolumn{4}{@{}l}{\textit{Fewer tokens read per output token} ($B = 2{,}048$)} \\
    StreamingLLM & Initial attention-sink tokens and the most recent tokens & position & \checkmark \\
    \quad + sys.\ prompt & System prompt, task instruction, and the most recent tokens & position & \checkmark \\
    Quest & 16-token pages with the highest attention upper bound, per KV head & token & \checkmark \\
    ST-Lite & Tokens ranked by attention prior, spatial saliency, and temporal gating, per KV head & step & \checkmark \\
    \textbf{\method} & \textbf{Top-$\boldsymbol{B}$ tokens by the indexer} & \textbf{token} & \checkmark \\
    \bottomrule
  \end{tabular}
  \caption{\textbf{Context access by method.} Select: selection frequency; Full: access to all screenshots at full resolution.}
  \label{tab:baselines}
\end{table}

\paragraph{Screenshot-history baselines.}
Short history retains the current screenshot and the four preceding screenshots, while representing earlier actions as text.
Reduced-resolution history retains the current screenshot and all textual history but downsamples historical screenshots to half or quarter side length using Lanczos resampling~\cite{turkowski1990filters}.
Downsampling is applied after the agent's image preprocessing.
When a screenshot becomes historical, we invalidate its cached representation and re-encode the affected suffix at the reduced resolution.

\paragraph{StreamingLLM.}
Our StreamingLLM~\cite{xiao2024streamingllm} adaptation retains the first four prompt tokens and the most recent $B-4$ prompt tokens.
StreamingLLM + sys.\ prompt instead retains the complete system prompt and task instruction outside the budget, allocating all $B$ slots to recent tokens.
Overlapping positions are counted only once.
Both variants preserve the original multimodal positions without position shifting.

\paragraph{Quest.}
Quest~\cite{tang2024quest} keeps the first two layers dense.
Each remaining layer independently selects 16-token pages for each KV head, reserving one page for the final prompt token within the budget.
For grouped-query attention, we score each page using the maximum attention upper bound across the query heads sharing that KV head.
Page metadata is updated incrementally as the history grows.

\paragraph{ST-Lite.}
We reimplement ST-Lite~\cite{zhou2026stlite} following its released code, using the fixed budget $B$.
Its selection combines an attention prior from the eight most recent prefill queries, smoothed by width-five average pooling, with spatial saliency on the current screenshot and temporal redundancy gating on historical screenshots.
The temporal gate suppresses approximately a $1-B/L_t$ fraction of historical visual tokens with the highest similarity to the current screenshot.
Each KV head selects $B-8$ prompt tokens and retains the last eight prompt tokens within the budget.
Selection is refreshed from the full history at each interaction step but remains fixed throughout the generated reply.

Our adaptation averages attention-prior scores within each GQA group and applies spatial smoothing on the actual screenshot token grid.
To reduce memory usage, we approximate temporal cosine similarities using fixed random projections of hidden states to 256 dimensions.
Compared with the released code, our observation window ends one position earlier, just before the final prompt token, so sparse attention also applies to the first generated token.

\subsection{Shared Engine and Timing Protocol}
\label{supp:timing}

\paragraph{Comparison scope.}
All methods use the shared inference engine described in \cref{sec:setup:baselines}, including dense prefill, FlashAttention~\cite{dao2022flashattention}, prefix caching, preallocated KV caches, and CUDA graphs.
Dense attention and \method without offloading both keep the full KV cache on the GPU; \method additionally stores its indexer keys there.
Our StreamingLLM, Quest, and ST-Lite adaptations also retain the full KV cache across interaction steps, restricting only the rows accessed during decoding.
Thus, their reported GPU memory usage includes auxiliary selection states but does not reflect the cache-eviction savings of the original methods.

We evaluate \method with KV offloading separately.
It stores the full KV cache in pinned host memory, while indexer keys and a working set of KV rows remain on the GPU.
Comparisons with GPU-resident dense attention therefore include the effects of both sparse decoding and KV placement.

\paragraph{Replay and measurement.}
For trajectory replays, we run each method separately on an exclusive node, using the same node for a given trajectory.
For steps completed by dense attention, all methods decode the same saved reply under teacher forcing, ensuring identical output-token workloads.
Beyond dense attention's memory limit, surviving methods use their own replies; these steps are excluded from total-time speedup comparisons.

We measure elapsed GPU time using CUDA events and device synchronization.
Model time includes visual encoding, language-model prefill, per-step selector preparation, and decoding, including token selection and KV reads.
It excludes CPU input preparation, reference-reply generation, cache allocation, and CUDA-graph capture.
Per-token decoding latency excludes per-step preparation and the first output token, while total model time includes both.

For KV offloading, timing includes layerwise transfers during prefill and candidate and on-demand KV reads during decoding.
We prefetch the next step's first-layer history KV after the current reply, outside the measured time.
This assumes that environment interaction can overlap with prefetching, although the replay does not measure this overlap.

For each reported step window, we sum model time over the same steps and trajectories and compute speedup as the ratio of dense to method total time.
A method must complete the entire window to receive a speedup.
We report peak allocated GPU memory over completed steps, including model weights, KV states, and selection buffers.
Host memory used for KV offloading is not included in this GPU memory measurement.

\section{Extended Evaluation Results}
\label{supp:accuracy}

This section extends the evaluations in \cref{sec:results} with accuracy breakdowns by visual dependency type, context length, and application domain.
We also discuss the limitations of these results.

\subsection{Offline Accuracy by Dependency Type and Context Length}
\label{supp:offline}

\paragraph{Accuracy remains comparable across dependency types.}
\method achieves the same observed strict accuracy as dense attention within each dependency type (\cref{tab:supp:types}).
Text and Table, the two largest categories, account for most of the accuracy gap between full-history methods and short history.
Chart recall remains challenging even with full history, while the small Content and Position groups do not support reliable method rankings.

\begin{table*}[t]
  \centering
  \small
  \setlength{\tabcolsep}{5pt}
  \begin{tabular}{@{}lr rrrrrrr>{\bfseries}r@{}}
    \toprule
    & & & Short & \multicolumn{2}{c}{Reduced res.} & StreamingLLM & & & \\
    Type & $n$ & Dense & history & $1/2$ & $1/4$ & + sys.\ prompt & ST-Lite & Quest & \method \\
    \midrule
    \csname @@input\endcsname figures/appendix/types.tex
    \bottomrule
  \end{tabular}
  \caption{\textbf{Strict accuracy by visual dependency type (\%).} Original StreamingLLM scores zero in every group.}
  \label{tab:supp:types}
\end{table*}

\paragraph{Accuracy differences show no consistent trend with context length.}
\label{supp:acc_length}

\begin{figure}[t]
  \centering
  \includegraphics[width=\linewidth]{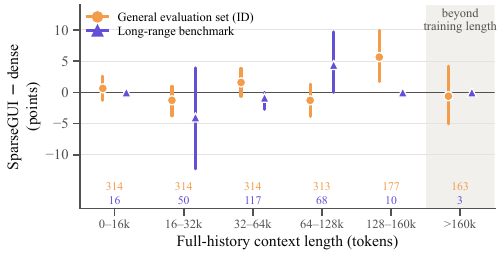}
  \caption{\textbf{Accuracy difference by context length.} Error bars: 95\% trajectory-bootstrap confidence intervals; counts: samples per bin.}
  \label{fig:acc_length}
\end{figure}

\Cref{fig:acc_length} shows no consistent trend in accuracy differences across context lengths. Most confidence intervals include zero, while the 128–160k ID bin favors SparseGUI.
However, evidence beyond the indexer's 160k-token training range remains limited, particularly for the long-range benchmark, which contains only three samples in this range.
The general ID evaluation provides additional evidence from 163 samples, although its confidence interval remains relatively wide.

\Cref{tab:supp:lengths} provides the detailed baseline results on the general evaluation set.
All methods are evaluated on the same steps within each full-history context-length bin.
Short history remains competitive with dense attention on ordinary ID steps, whereas reduced-resolution history loses accuracy in several longer-context groups.
This contrasts with the long-range benchmark, where distant visual facts are required by construction.
Unlike the general evaluation set, our long-range benchmark explicitly requires actions to depend on earlier visual evidence.
This distinction highlights why context length alone is insufficient to evaluate long-range visual dependency.

\begin{table*}[t]
  \centering
  \small
  \setlength{\tabcolsep}{4.5pt}
  \begin{tabular}{@{}lr rrrrrrr>{\bfseries}r@{}}
    \toprule
    & & & Short & \multicolumn{2}{c}{Reduced res.} & StreamingLLM & & & \\
    Context & $n$ & Dense & history & $1/2$ & $1/4$ & + sys.\ prompt & ST-Lite & Quest & \method \\
    \midrule
    \csname @@input\endcsname figures/appendix/lengths.tex
    \bottomrule
  \end{tabular}
  \caption{\textbf{General evaluation accuracy (\%).} Length rows: ProCUA-SFT (ID), in tokens; last row: all AgentNet (OOD) steps. Original StreamingLLM scores zero throughout.}
  \label{tab:supp:lengths}
\end{table*}

\subsection{Online Evaluation on OSWorld}
\label{supp:osworld}

\paragraph{Online evaluation follows EvoCUA's protocol.}
We follow EvoCUA's evaluation protocol on OSWorld-Verified, with the maximum number of interaction steps
increased to 100.~\cite{xie2024osworld}.
The 361-task set excludes tasks requiring Google Drive.
Each task is evaluated once using greedy decoding, a 100-step limit, and the official task evaluator.
We compare short history, full-history dense attention, and full-history \method.

\paragraph{OSWorld-V2 provides limited evidence.}
We also evaluate short history, dense attention, and \method on the 108-task OSWorld-V2 benchmark~\cite{yuan2026osworld2} (\cref{tab:supp:osworldv2}).
None achieves full credit on any task, and mean partial-credit scores remain below 1.5\% across all three settings.
Given the uniformly low performance, this evaluation does not provide sufficient evidence to meaningfully compare the methods.

\begin{table}[t]
  \centering
  \small
  \setlength{\tabcolsep}{4pt}
  \begin{tabular}{@{}l r r r@{}}
    \toprule
    Setting & Score & Full & Nonzero \\
    \midrule
    Short history & 1.46 & 0 & 10 \\
    Dense & 0.76 & 0 & 8 \\
    \method & 0.95 & 0 & 11 \\
    \bottomrule
  \end{tabular}
  \caption{\textbf{OSWorld-V2 results on 108 tasks.} Score: mean partial-credit task score (\%). Full: tasks with full credit. Nonzero: tasks with a positive score.}
  \label{tab:supp:osworldv2}
\end{table}

\subsection{Scope and Limitations}
\label{supp:scope}

Our evaluations use a single backbone, and the online experiments include only one run per setting, limiting conclusions about variation across models or repeated runs.
Some ProCUA training trajectories also share initial environment setups with OSWorld-Verified, although their tasks and rollouts are newly generated.
Because we have not retrained after excluding these setups, the online results do not establish generalization to entirely unseen initial environments.

The long-range benchmark isolates dependencies on earlier visual facts but does not cover all forms of GUI interaction.
Finally, our efficiency improvements primarily concern decoding: prefill remains dense, and host-memory usage for KV offloading continues to grow with context length.

\section{Additional Ablations}
\label{supp:ablation}

\subsection{Budget Sensitivity}
\label{supp:budget}

We evaluate the sensitivity of \method to the selection budget $B$, varying it from 256 to 8{,}192 without retraining the indexer.
Experiments cover all 264 long-range samples and a 600-step subset of the general evaluation set, comprising 100 samples from each of the six context-length bins and 469 trajectories.
Paired comparisons use the $B=2{,}048$ baseline from the same experimental sweep.

\begin{figure}[t]
  \centering
  \includegraphics[width=\linewidth]{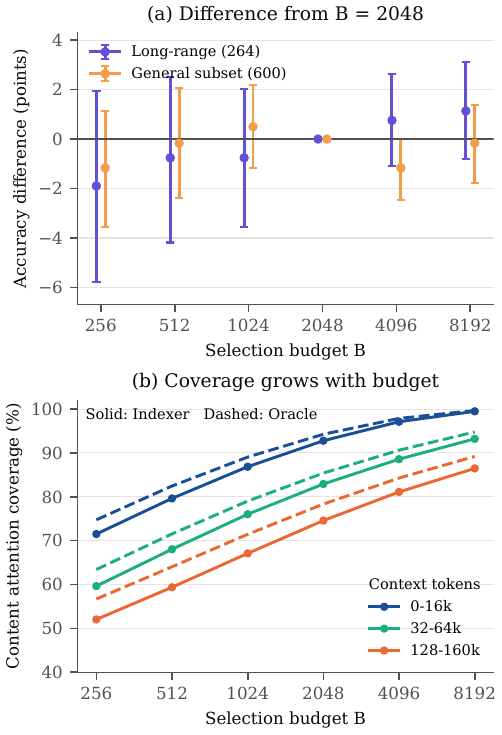}
  \caption{\textbf{Budget sensitivity.}
  (a) Paired accuracy differences relative to $B=2{,}048$, with 95\% trajectory-bootstrap confidence intervals.
  (b) Content attention coverage across selection budgets and context lengths. Each displayed length group contains 100 steps.}
  \label{fig:supp:budget}
\end{figure}

\Cref{fig:supp:budget}(a) shows limited accuracy sensitivity across the evaluated budgets.
All overall paired differences have confidence intervals that include zero.
On the long-range benchmark, strict accuracy rises from 47.0\% at $B=256$ to 50.0\% at $B=8{,}192$ and never drops as $B$ grows.
Small budgets also make predictions less stable: $B=256$ changes 27 of 264 outcomes relative to the default, whereas $B=4{,}096$ changes 6.
These results indicate low sensitivity to $B$; however, overlapping intervals do not establish that budgets are equivalent, nor do they identify an optimal budget.

Larger budgets consistently improve \emph{content attention coverage}, defined as the fraction of dense attention mass on eligible prompt tokens captured by the selected set.
We measure coverage using dense-model decoding queries on the 500 general-subset samples within 160k tokens.
As shown in \cref{fig:supp:budget}(b), coverage increases with $B$ but decreases with context length at a fixed budget.
Even at $B=256$, the indexer captures 60.7\% of this mass, compared with 1.1\% for random selection and 1.6\% for the most recent tokens.
Since accuracy barely changes while coverage grows substantially with $B$, the additional tokens add little: the relevant information is concentrated in a small subset of the visual history. At the same budget, which tokens are selected matters far more than how many (60.7\% vs.\ 1.1--1.6\% coverage).

\paragraph{We keep $B=2{,}048$ because smaller budgets save little time.}
At 208k tokens, indexer scoring and top-$B$ selection take 6.18\,ms per output token across 36 layers, whereas gathering and attending to the selected tokens take 2.08\,ms.
Reducing $B$ shrinks mainly the second cost; we do not measure end-to-end latency at other budgets.
$B$ also leaves the stored KV history unchanged.
The default keeps 83.2\% coverage, compared with 60.7\% at $B=256$, at a small cost.

\subsection{Re-selection Frequency}
\label{supp:interval}

We examine how frequently the indexer must update its token selection during decoding.
The re-selection interval $K$ specifies the number of consecutive output tokens sharing one selection, with $K=1$ corresponding to the default per-token selection and $K=\infty$ to selection once per interaction step.
We evaluate $K\in\{1,2,4,8,16,32,\infty\}$ using the same indexer checkpoint, $B=2{,}048$, 13 resident tokens, and dense prefill.
All variants also retain previously generated tokens in the current reply.

Accuracy is evaluated on the 264 long-range samples and the 600-step general subset from \cref{supp:budget}.
These experiments were run separately from the budget sweep, so their default results may differ slightly.
For efficiency measurements, we replay identical reference replies under each $K$ on the 500 general-subset samples within 160k tokens, keeping the KV cache on the GPU and reporting the median of three runs.

\begin{table}[t]
  \centering
  \footnotesize
  \setlength{\tabcolsep}{3pt}
  \begin{tabular}{@{}l rrr r rr@{}}
    \toprule
    & \multicolumn{3}{c}{Long-range (264)}
    & General (600)
    & \multicolumn{2}{c}{Decoding} \\
    \cmidrule(lr){2-4}
    \cmidrule(lr){5-5}
    \cmidrule(l){6-7}
    $K$ & Strict & Action & No call
    & Acc. & ms/token & Speedup \\
    \midrule
    Dense & 48.9 & 83.7 & 0 & 53.2 & -- & -- \\
    \midrule
    \textbf{1} & \textbf{48.9} & \textbf{85.6} & 0
    & \textbf{53.8} & 32.63 & $1.000\times$ \\
    2 & 48.5 & 85.2 & 1 & 53.7 & 30.95 & $1.054\times$ \\
    4 & 36.4 & 69.3 & 32 & 45.5 & 30.09 & $1.084\times$ \\
    8 & 18.2 & 37.5 & 124 & 29.5 & 29.65 & $1.101\times$ \\
    16 & 10.2 & 30.3 & 154 & 24.2 & 29.42 & $1.109\times$ \\
    32 & 9.1 & 24.6 & 163 & 20.5 & 29.31 & $1.113\times$ \\
    $\infty$ & 10.6 & 83.3 & 5 & 33.2 & 29.22 & $1.117\times$ \\
    \bottomrule
  \end{tabular}
  \caption{\textbf{Re-selection interval.}
  Accuracy in \%. ``No call'' counts long-range samples without a valid tool call.
  Speedup measures per-token decoding latency relative to $K=1$ under forced replay.
  Bold indicates the default configuration.}
  \label{tab:supp:interval}
\end{table}

\begin{table}[t]
  \centering
  \footnotesize
  \setlength{\tabcolsep}{3pt}
  \begin{tabular}{@{}llrl@{}}
    \toprule
    Selector & Policy & Strict & $\Delta$ vs.\ fixed \\
    \midrule
    Indexer & Fixed & 48.9 & -- \\
    Indexer & Excluded & 16.7
    & $-32.2$ $[-39.2,-25.3]$ \\
    Indexer & Selectable & 49.6
    & $+0.8$ $[-0.7,+2.3]$ \\
    \midrule
    Oracle & Fixed & 50.4 & -- \\
    Oracle & Excluded & 6.1
    & $-44.3$ $[-51.3,-37.1]$ \\
    Oracle & Selectable & 50.0
    & $-0.4$ $[-2.8,+1.7]$ \\
    \bottomrule
  \end{tabular}
  \caption{\textbf{Resident-token policies.}
  Strict accuracy (\%) on 264 long-range samples.
  Differences relative to fixed retention are reported in percentage points with 95\% trajectory-bootstrap confidence intervals.}
  \label{tab:supp:resident}
\end{table}

\begin{table}[t]
  \centering
  \small
  \setlength{\tabcolsep}{3pt}
  \begin{tabular}{@{}l l c@{}}
    \toprule
    Method & Output at step 15 & Strict \\
    \midrule
    Dense (full history)  & \texttt{=SUM(Sheet1.E4)}     & \checkmark \\
    Short history         & \texttt{=Sheet1.B4}          & $\times$ \\
    Reduced res.\ 1/2     & \texttt{=Sheet1.D4}          & $\times$ \\
    Reduced res.\ 1/4     & \texttt{=SUM(Sheet1.Actual)} & $\times$ \\
    StreamingLLM          & no tool call                 & $\times$ \\
    \quad + sys.\ prompt  & press Tab                    & $\times$ \\
    Quest                 & \texttt{=Sheet1.B4}          & $\times$ \\
    ST-Lite               & \texttt{=Sheet1.D4}          & $\times$ \\
    \midrule
    \textbf{\method}      & \texttt{=Sheet1.E4}          & \checkmark \\
    \bottomrule
  \end{tabular}
  \caption{\textbf{Outputs on the case in \cref{fig:supp:case}.} Reference action: type \texttt{=Sheet1.E4}. The strict scorer requires the cell reference \texttt{E4}.}
  \label{tab:supp:case}
\end{table}

\begin{figure*}[t]
  \centering
  \includegraphics[width=\textwidth]{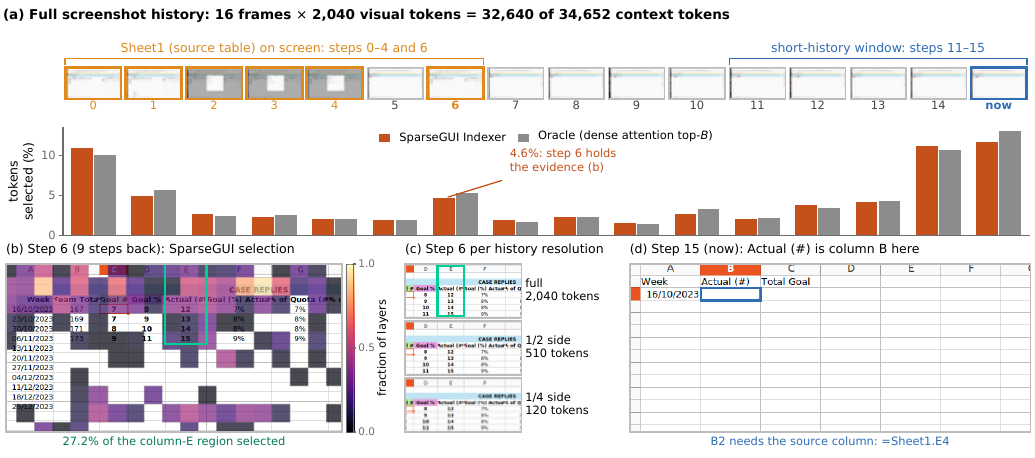}
  \caption{\textbf{Step 15 requires visual evidence from an earlier screenshot.}
(a) Share of visual tokens selected from each frame when generating the first token of \texttt{E4}, averaged over 36 layers; Oracle uses dense-attention top-$B$ on the same reply prefix.
(b) \method's selection on the step-6 table; color indicates the fraction of layers selecting each token, and the green box marks the annotated evidence region.
(c) The evidence region at each history variant's input resolution, upsampled for display.
(d) Current screen with target cell B2 outlined.}
  \label{fig:supp:case}
\end{figure*}

\paragraph{Accuracy degrades beyond $K=2$.}
\Cref{tab:supp:interval} extends the main-text analysis to additional intervals and the general evaluation subset.
At $K=2$, paired accuracy differences relative to $K=1$ are $-0.4$ points (95\% CI: $[-2.6,+1.9]$) on the long-range benchmark and $-0.2$ points ($[-1.8,+1.5]$) on the general subset.
At $K=4$, these differences widen to $-12.5$ ($[-17.5,-7.6]$) and $-8.3$ ($[-11.4,-5.4]$) points, respectively.
The general subset shows its largest loss at $K=4$ for contexts beyond 160k tokens ($-17.0$ points).

\paragraph{Intermediate intervals introduce generation failures.}
At $K\in\{8,16,32\}$, general-subset accuracy falls below that of $K=\infty$ (29.5\%, 24.2\%, and 20.5\% versus 33.2\%).
On the long-range benchmark, the number of samples without a valid tool call increases from 32 at $K=4$ to 163 at $K=32$, compared with only 5 at $K=\infty$.
Observed failures include repeated \texttt{</think> Action:} patterns and inconsistent action syntax.
On the general subset, replies reaching the generation limit also increase from none at $K=1$ to 29 at $K=16$.
These observations suggest that changing the selected context during a reply can disrupt output structure, whereas selecting once per step largely preserves action format but substantially reduces strict accuracy.

\paragraph{Less frequent selection offers modest speedups.}
Per-token re-selection accounts for only about 3.4\,ms of the 32.6\,ms decoding latency, so even eliminating it entirely yields at most a $1.117\times$ speedup.
Given this limited gain and the accuracy loss at larger $K$, we retain per-token selection ($K=1$) as the default.

\subsection{Resident-Token Accessibility}
\label{supp:resident}

While \cref{sec:ablation} examines the role of resident tokens in indexer training, we investigate how these tokens should be handled during inference.
Specifically, we compare three policies:
\emph{Fixed}, which always retains resident tokens outside the selection budget;
\emph{Excluded}, which prevents attention to these tokens;
and \emph{Selectable}, which allows them to compete with other prompt tokens for the same $B$ slots.
All configurations retain the current reply and use the same learned indexer or attention-based Oracle, without retraining.

Excluding resident tokens substantially reduces strict accuracy for both the learned indexer (48.9\% to 16.7\%) and Oracle (50.4\% to 6.1\%).
In contrast, making these tokens dynamically selectable yields accuracy comparable to fixed retention, with paired confidence intervals that include zero.
These results highlight the importance of keeping resident tokens accessible during inference, while suggesting that unconditional retention may not be necessary.

\section{Case Studies}
\label{supp:case}
\label{supp:selection}
\label{supp:qualitative}

\begin{figure*}[t]
  \centering
  \includegraphics[width=\textwidth]{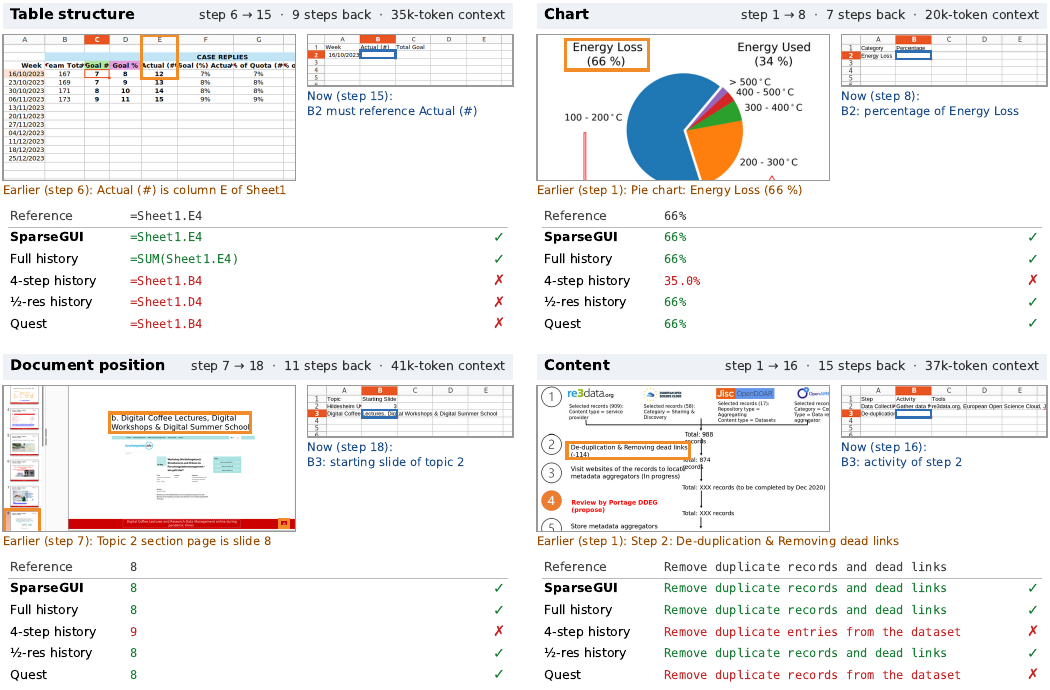}
  \caption{\textbf{Examples across four evidence types.}
  Four selected \method successes pair earlier visual evidence with the required actions.
  Full history uses dense attention; 4-step and $1/2$-res history are the short-history and reduced-resolution baselines.
  Checkmarks indicate strict correctness.
  The table-structure case also appears in \cref{fig:supp:case}.}
  \label{fig:supp:cases}
\end{figure*}

We study long-range samples qualitatively: one case in depth (\cref{supp:case:column}) and three further cases with other evidence types (\cref{supp:case:types}).

\subsection{Recalling a Column from Nine Screenshots Back}
\label{supp:case:column}

We follow the table-structure example of \cref{fig:teaser} from the screenshot that holds the evidence to the action that needs it.
Beyond the teaser's single heatmap, the case shows where the evidence sits in the full screenshot history, what each reduced history variant receives, and how every baseline answers.

\paragraph{Task and evidence.}
The task asks the agent to summarize weekly data from Sheet1 in a new sheet named Q4 Performance, and the agent first copies the data there.
At step 15 it must type a formula into cell B2 that references the ``Actual (\#)'' value of the first week.
The source table shows this field in column E, with values 12--15 in rows 4--7 (\cref{fig:supp:case}b).
The table appears only in steps 0--4, partly behind a dialog in steps 2--4, and in step 6; from step 7 onward, every screenshot shows the new sheet (\cref{fig:supp:case}a).
The text history does not record the column either: the instruction names only column A, and the earlier actions type headers and the formula \texttt{=Sheet1.A4}.
The reference action \texttt{=Sheet1.E4} therefore depends on a screenshot at least nine steps back.

\paragraph{Why full history at original resolution.}
Each screenshot costs 2{,}040 visual tokens, so the 16 frames fill 32{,}640 of the 34{,}652 context tokens.
Original resolution denotes the visual-token resolution after the backbone's standard preprocessing: the processor resizes each $1920\times1080$ screenshot to $1920\times1088$ and merges patches into a $34\times60$ token grid.
Short history keeps the current screenshot and the four preceding ones (steps 11--15), none of which shows the source table.
Reduced-resolution history keeps every frame but shrinks each historical screenshot to 510 tokens at half side length or 120 tokens at quarter side length.
At half side length, the column letters and headers remain readable but blur; at quarter side length, they become illegible (\cref{fig:supp:case}c).

\paragraph{\method retrieves the evidence region.}
At the first token of \texttt{E4}, \method selects 27.2\% of the key region in step 6, against 4.6\% of the whole frame (\cref{fig:supp:case}a,b); Oracle selects 38.1\%.
Step 0 shows the same table, and \method selects 33.1\% of the same region there (Oracle: 35.9\%).
Frame 0 and the two latest frames receive the largest shares (11.0\%, 11.2\%, and 11.7\%), while the new-sheet frames 7--11 receive 1.6--2.7\% each.
Oracle's per-frame shares follow the same profile.

\paragraph{Why the baselines fail.}
\Cref{tab:supp:case} lists every method's output on this step.
Short history and Quest both type the wrong reference \texttt{=Sheet1.B4}.
Column B is where ``Actual (\#)'' sits in the new sheet on the current screen (\cref{fig:supp:case}d), but Sheet1 stores it in column E.
Both models thus likely take the column letter from the current screen instead of the earlier Sheet1 screenshot.
Short history never sees the source table; Quest keeps the full history but reaches only 0.5\% decode-averaged key-region recall.
Half-resolution history and ST-Lite type \texttt{=Sheet1.D4}, which points to the adjacent ``Goal \%'' column.
At quarter resolution, the model names the column by its header text, which is not a valid cell reference.
ST-Lite keeps the full history but selects none of the key region (0.0\% decode-averaged key-region recall), so it reads the wrong column.
StreamingLLM keeps only the first tokens and the most recent tokens, which exclude the system prompt and the screenshot history; it writes a natural-language answer with no tool call. With the system prompt kept, it presses Tab.

\paragraph{The strict scorer checks the recalled evidence.}
The scorer accepts any typed formula whose cell reference is \texttt{E4}, so dense attention's \texttt{=SUM(Sheet1.E4)} counts as correct.
It rejects \texttt{=Sheet1.D4}, although that output has the correct action type, sheet name, row, and formula syntax.
Action-type accuracy would count all seven typed outputs in \cref{tab:supp:case} as correct, so it cannot separate methods that recall the evidence from methods that guess a plausible column.

\subsection{Other Evidence Types}
\label{supp:case:types}

\Cref{fig:supp:cases} adds three cases with chart, document-position, and content evidence.
Short history fails all four cases, where the evidence lies 7--15 steps back.
On these cases, which we selected among \method's successes, half-resolution history fails one case and Quest fails two.

\end{document}